%% file: main.tex
\PassOptionsToPackage{table}{xcolor}
\documentclass[10pt,twocolumn,letterpaper]{article}

\usepackage[pagenumbers]{cvpr} 

\input{preamble}
\input{preprint-settings}

\definecolor{cvprblue}{rgb}{0.21,0.49,0.74}
\usepackage[pagebackref,breaklinks,colorlinks,allcolors=cvprblue]{hyperref}

\def\confName{CVPR}
\def\confYear{2027}

\usepackage{booktabs}
\usepackage{multirow}
\usepackage[table]{xcolor}
\definecolor{rank1}{HTML}{BDDDF8}
\definecolor{rank2}{HTML}{DDF2FF}
\definecolor{rank3}{HTML}{EDF5FD}
\definecolor{rank4}{HTML}{FFFFFF}

\title{AutoCache: Agent-Designed Caching\\
for Image and Video Generation}

\input{public-authors}

\makeatletter
\g@addto@macro\@maketitle{\input{teaser}}
\makeatother

\input{reference-names}
\begin{document}
\addtocontents{toc}{\protect\noindent\protect\textbf{Main Paper}\protect\par\protect\nopagebreak\protect\smallskip}
\hypersetup{hypertexnames=false}
\maketitle
\PublicEmailFootnote
\input{sec/0_abstract}    
\input{0_intro}
\input{1_related}
\input{2_method}
\input{3_exp}
\input{4_conclusion}
\input{llm_usage}
{
    \small
    \bibliographystyle{ieeenat_fullname}
    \bibliography{main}
}

\clearpage
\setcounter{page}{1}
\onecolumn
\raggedbottom
\suppressfloats[t]
\begin{nolinenumbers}
\begingroup
\centering
\Large
\textbf{\thetitle}\par
\vspace{0.5em}
Supplementary Material\par
\vspace{1.0em}
\endgroup
\end{nolinenumbers}
\appendix
\setcounter{table}{0}
\setcounter{figure}{0}
\renewcommand{\thetable}{S\arabic{table}}
\renewcommand{\thefigure}{S\arabic{figure}}
\renewcommand{\theHtable}{supp.\arabic{table}}
\renewcommand{\theHfigure}{supp.\arabic{figure}}
\addtocontents{toc}{\protect\vspace{2\baselineskip}\protect\setcounter{tocdepth}{2}\protect\noindent\protect\textbf{Appendix}\protect\par\protect\nopagebreak\protect\smallskip}
\begingroup
\setcounter{tocdepth}{2}
\makeatletter
\patchcmd{\l@section}{1.0em}{0.3em}{}{}
\makeatother
\renewcommand{\contentsname}{Contents}
\hypersetup{linktoc=all}
\tableofcontents
\endgroup
\clearpage
\input{5_supp}

\end{document}

%% file: preamble.tex
\usepackage{algorithm}
\usepackage{algpseudocode}
\usepackage{longtable}
\usepackage{listings}
\usepackage[skins,breakable]{tcolorbox}

\usepackage{placeins}

%% file: preprint-settings.tex
\ifdefined\nolinenumbers\else
  \newenvironment{nolinenumbers}{}{}
\fi

%% file: public-authors.tex
\definecolor{headerurl}{RGB}{208,25,66}
\newcommand{\PublicAuthorNames}{Canyu Shen$^{1}$ \qquad Yang Chen$^{1}$ \qquad Gezhi Zhu$^{1}$\\[0.15em]
Xuemei Zhou$^{2}$ \qquad Teng Long$^{3}$ \qquad Vincent Tao Hu$^{1,\dagger}$}
\newcommand{\PublicAffiliations}{{\normalsize $^{1}$~School of Software Engineering, Huazhong University of Science and Technology}\\[0.1em]
{\normalsize $^{2}$~Centrum voor Wiskunde en Informatica (CWI)} \qquad {\normalsize $^{3}$~University of Trento}}
\newcommand{\PublicProjectLink}{\\[0.55em]{\small Project page \& Code: {\hypersetup{urlcolor=headerurl}\url{https://hulab.page/autocache_page/}}}}
\newcommand{\PublicAuthorBlock}{\PublicAuthorNames\\[0.45em]\PublicAffiliations\PublicProjectLink}
\makeatletter
\newcommand{\PublicEmailFootnote}{%
  \begingroup
  \renewcommand{\@makefntext}[1]{\noindent\raggedright##1}%
  \footnotetext{\textsuperscript{\ensuremath{\dagger}}Vincent Tao Hu is the project leader. Emails: Canyu Shen
  (\href{mailto:scy}
  {\texttt{120408scy@gmail.com}}), Vincent Tao Hu (\href{mailto:taohu620@gmail.com}{\texttt{taohu620@gmail.com}}).}%
  \endgroup
}
\makeatother
\author{\PublicAuthorBlock}
\hypersetup{pdfauthor={Canyu Shen, Yang Chen, Gezhi Zhu, Xuemei Zhou, Teng Long, Vincent Tao Hu},pdfsubject={Research preprint}}

%% file: teaser.tex
\begin{center}
\begin{minipage}{\textwidth}
    \centering
    \includegraphics[width=\textwidth]{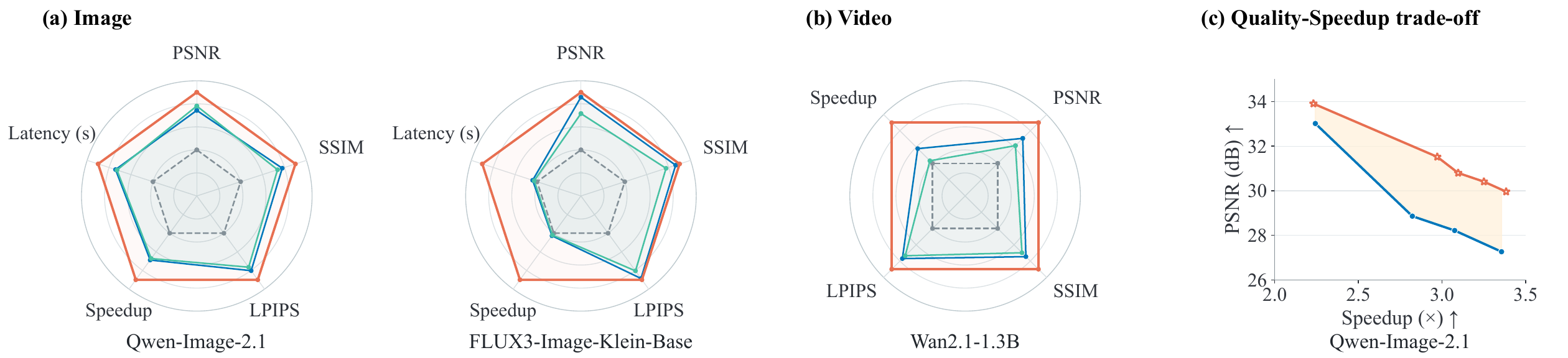}
    \par\vspace{3pt}
    \begingroup
    \fontsize{9}{11}\selectfont
    \setlength{\unitlength}{1pt}
    \newcommand{\teaserswatch}[3]{%
      \begin{picture}(18,4)%
        \color[HTML]{#1}\linethickness{#3}%
        \ifnum#2=1\relax
          \multiput(0,2)(4,0){5}{\line(1,0){2}}%
        \else
          \put(0,2){\line(1,0){18}}%
        \fi
        \put(9,2){\circle*{2.2}}%
      \end{picture}}
    \makebox[\textwidth][c]{%
      \teaserswatch{839098}{1}{0.6pt}\hspace{0.4em}TeaCache~\cite{liu2025teacache} (CVPR 2025)\hspace{1.3em}%
      \teaserswatch{0077BB}{0}{0.6pt}\hspace{0.4em}SeaCache~\cite{chung2026seacache} (CVPR 2026)\hspace{1.3em}%
      \teaserswatch{47C1A3}{0}{0.6pt}\hspace{0.4em}DiCache~\cite{bu2025dicache} (ICLR 2026)\hspace{1.3em}%
      \teaserswatch{E76F51}{0}{0.9pt}\hspace{0.4em}AutoCache (Ours)}%
    \par
    \endgroup
    \captionsetup{hypcap=false}
    \vspace{-4pt}
    \captionof{figure}{\textbf{AutoCache improve reference fidelity and speed.} Radars use $\mathrm{AutoCache}_{\mathrm{Best}}$ from Tables~\ref{tab:quantitative-comparison-a} and~\ref{tab:quantitative-comparison-b}. Per-metric min--max scaling maps the worst and best displayed methods to radii 0.4 and 0.9. Panel (c) shows PSNR--speedup pairs for Qwen-Image-2.1.}
    \label{fig:overview}
\end{minipage}
\end{center}
\vspace{-4pt}

%% file: sec/0_abstract.tex
\begin{abstract}
Diffusion sampling is expensive because it repeatedly evaluates a large backbone. Caching accelerates it by reusing computations across steps. Existing methods use hand-designed signals and decision rules to determine when reuse is appropriate. These choices require expertise to develop. We introduce AutoCache, a training-free framework that uses a large language model (LLM) search agent to automatically discover caching policies for image and video generation. Each policy extracts signals from the sampling state and decides whether to compute the full backbone or reuse its cached residual. AutoCache searches these policies through repeated proposal and evaluation. The selected policies run directly during sampling without additional LLM calls. Across Qwen-Image-2.1, FLUX3-Image-Klein-Base, and Wan2.1-T2V-1.3B, one selected policy per backbone achieves 1.99--3.14$\times$ speedups over uncached inference while improving reference fidelity over the evaluated caching baselines. Our code will be released.
\end{abstract}

%% file: 0_intro.tex
\section{Introduction}
\label{sec:intro}






Diffusion and flow-matching models generate images and videos through repeated neural-network evaluations~\cite{song2021ddim,lipman2023flowmatching,liu2023rectifiedflow}. For Transformer-based generators, repeatedly evaluating the backbone incurs substantial inference cost~\cite{liu2025teacache,ma2025magcache}. Feature caching reduces this cost by reusing computations across sampling steps without updating the backbone weights~\cite{ma2024deepcache,zhao2025pab,liu2025teacache,bu2025dicache}. Its effectiveness depends on deciding when a previous computation remains useful and when the backbone must refresh it~\cite{bu2025dicache,chung2026seacache}.

Early methods reuse features according to predefined schedules~\cite{ma2024deepcache,selvaraju2024fora}. Adaptive methods instead use runtime signals to decide when to refresh, allowing decisions to vary across samples and sampling stages~\cite{liu2025teacache,bu2025dicache,chung2026seacache}. These signals can reflect changes in timestep-modulated features, shallow-layer outputs, or spectral content.
Caching methods expose different quality--cost trade-offs through their signals, refresh rules, and calibration procedures~\cite{liu2025teacache,bu2025dicache,chung2026seacache,ma2025magcache,peng2026ertacache}.TeaCache, DiCache, and SeaCache use hand-designed signals and adjustable thresholds to control cache reuse. Tuning these thresholds changes the quality--cost trade-off within a fixed decision rule. ECAD~\cite{aggarwal2026ecad} instead automates the search for caching schedules.

LLMs have been used to construct programs and revise heuristics from execution feedback~\cite{romeraparedes2024funsearch,liu2024eoh,lange2026shinkaevolve}. These results motivate a more flexible cache-design question: can an LLM search agent use generation feedback to discover both what to measure and when to refresh? This question shifts the object of search from the parameters of a predefined rule to the executable policy itself.

AutoCache is a training-free framework in which an LLM searches two executable functions: a signal extractor for the current sampling state and a decision rule for backbone refresh or cached-residual reuse. Candidates are evaluated on a fixed development set. Feedback includes code, quality, cost, and execution outcomes. The agent can also inspect trajectories or request diagnostic probes before further proposals. Its context retains both Pareto-frontier and target-satisfying policies.

We evaluate AutoCache on image and video generation tasks (Figure~\ref{fig:overview}). With one selected policy per backbone, AutoCache improves reference fidelity over the evaluated caching baselines. On Qwen-Image-2.1, it achieves 0.070 LPIPS with a $3.14\times$ speedup over full computation. On FLUX3-Image-Klein-Base, it reaches 0.018 LPIPS with a $1.99\times$ speedup. On Wan2.1-T2V-1.3B, it achieves 0.065 LPIPS with a $2.34\times$ speedup. We further evaluate frozen-policy transfer across benchmarks and backbones. Our main contributions are as follows:
\begin{itemize}
    \item We introduce AutoCache, a training-free framework that uses an LLM agent to automatically design caching policies for visual generation. 
    \item We jointly search for signal extractors and reuse rules, using generation quality and inference cost to guide policy refinement.
    \item Experiments on image and video backbones demonstrate improved quality--latency trade-offs. The discovered policies remain effective when transferred to other benchmarks and backbones.
\end{itemize}

%% file: 1_related.tex
\section{Related Work}

\paragraph{Cache-based acceleration.}
Feature caching reduces sampling cost by reusing earlier computations. DeepCache~\cite{ma2024deepcache} reuses U-Net features, and PAB~\cite{zhao2025pab} broadcasts attention outputs across video-generation steps. Adaptive methods use signals from timestep-modulated features, shallow-layer probes, or spectral changes to control refreshes~\cite{liu2025teacache,bu2025dicache,chung2026seacache}; TaylorSeer~\cite{liu2025taylorseer} instead improves reuse through feature prediction. Automatic schedule construction is also established: ERTACache~\cite{peng2026ertacache} uses offline error profiling, and ECAD~\cite{aggarwal2026ecad} searches caching schedules with a genetic algorithm. AutoCache represents each caching policy as an executable signal
extractor and a decision function that uses the current sampling state.

\paragraph{LLM-based program and heuristic search.}
FunSearch~\cite{romeraparedes2024funsearch} and Evolution of Heuristics~\cite{liu2024eoh} improve executable programs through evaluation feedback. Later work studies how to organize that search: ADAS~\cite{hu2025adas} uses an archive of generated agent programs, MCTS-AHD~\cite{zheng2025mctsahd} explores a tree of heuristics, and ShinkaEvolve~\cite{lange2026shinkaevolve} combines archive-based proposals with novelty filtering and adaptive LLM selection. CALM~\cite{huang2026calm} additionally updates the language model through reinforcement learning; AutoCache keeps its search LLM fixed. OPAL~\cite{bai2026reactive} is especially relevant to the editable interface because its agent can revise both analysis and optimizer programs during training. AutoCache evaluates candidate policies through image or video generation during offline search, then deploys the selected policies without further LLM calls.

%% file: 2_method.tex
\section{Method}

\begin{figure*}[t]
    \centering
    \includegraphics[width=\textwidth]{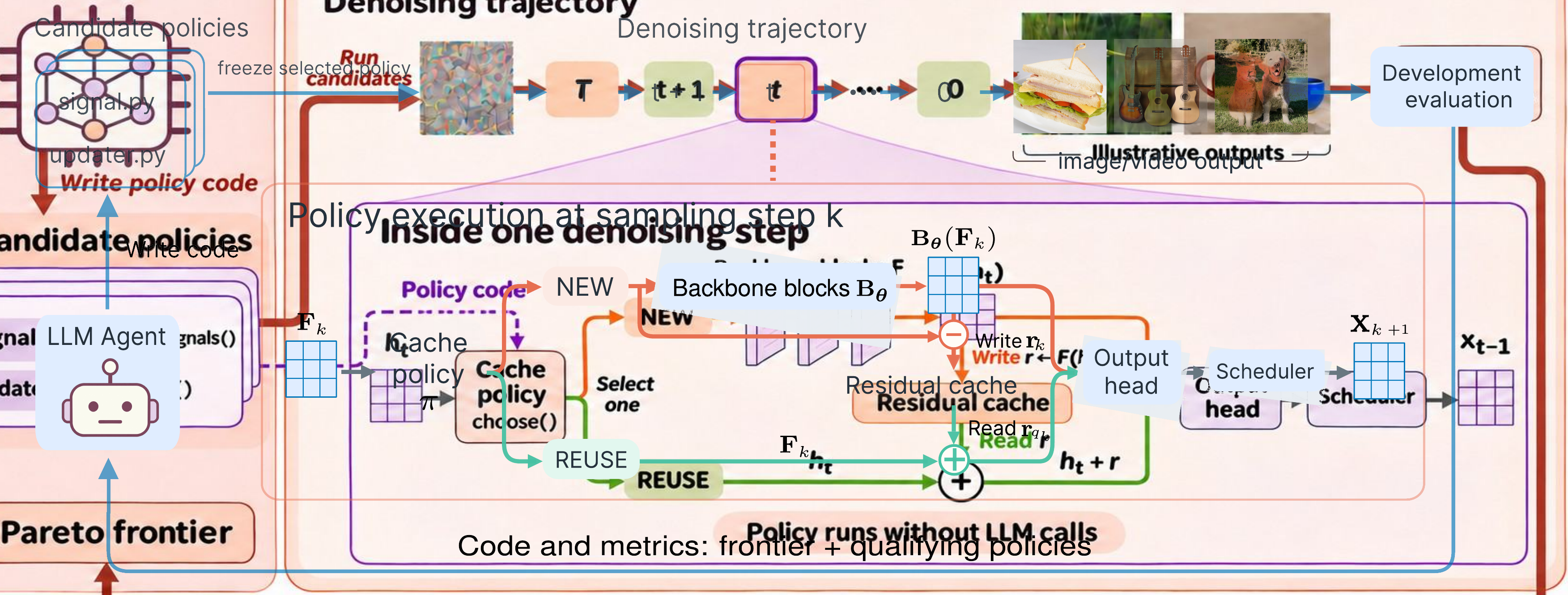}
    \par\vspace{-3pt}
    \caption{\textbf{The agent searches over both cache signals and decision rules using generation feedback.} The selected policy chooses NEW or REUSE at each step without further LLM calls.}
    \label{fig:method}
\vspace{-10pt}
\end{figure*}

AutoCache searches for caching policies that reduce the number of full backbone evaluations (NFE) and generation latency while meeting specified quality targets (Figure~\ref{fig:method}). The agent designs both the signals measured during sampling and the rule that uses them to refresh or reuse the cache. A glossary of vocabulary and notation is provided in Supplementary Material~\ref{app:vocabulary}.

\subsection{Residual Caching in Flow-Matching Models}
\label{sec:caching-preliminaries}

We retain residual-cache execution~\cite{liu2025teacache,bu2025dicache} and search its control policy. For a flow-matching model~\cite{lipman2023flowmatching,liu2023rectifiedflow}, let $\mathbf{x}_k$, $\sigma_k$, $t_k$, and $\mathbf c$ denote the latent, noise level, model timestep, and conditioning. The input embedding $\mathbf F_k=\mathbf E_{\boldsymbol\theta}(\mathbf x_k)$ passes through the backbone blocks $\mathbf B_{\boldsymbol\theta}$ and the output head $\mathbf P_{\boldsymbol\theta}$. One Euler sampling step is

\par\vspace{-4pt}
\begin{equation}
\begin{aligned}
\mathbf{v}_k &= \mathbf{P}_{\boldsymbol{\theta}}\!\left(\mathbf{B}_{\boldsymbol{\theta}}(\mathbf{F}_k;t_k,\mathbf{c});t_k,\mathbf{c}\right),\\
\mathbf{x}_{k+1} &= \mathbf{x}_k+(\sigma_{k+1}-\sigma_k)\mathbf{v}_k,
\end{aligned}
\label{eq:flow-euler}
\end{equation}
\par\vspace{-4pt}
\noindent where $\sigma_{k+1}<\sigma_k$. AutoCache retains the original solver and only reduces the number of evaluations of $\mathbf{B}_{\boldsymbol{\theta}}$.

A policy chooses $a_k\in\{\mathrm{NEW},\mathrm{REUSE}\}$ before these blocks run. Let $q_k<k$ be the last refresh step and $\mathbf{r}_{q_k}$ its cached output-minus-input residual. The features passed to $\mathbf{P}_{\boldsymbol{\theta}}$ are
\par\vspace{-4pt}
\begin{equation}
\widehat{\mathbf{F}}_k =
\begin{cases}
\mathbf{B}_{\boldsymbol{\theta}}(\mathbf{F}_k;t_k,\mathbf{c}), & a_k=\mathrm{NEW},\\
\mathbf{F}_k+\mathbf{r}_{q_k}, & a_k=\mathrm{REUSE}.
\end{cases}
\label{eq:cache-features}
\end{equation}
\par\vspace{-4pt}
\noindent A refresh stores $\mathbf r_k=\widehat{\mathbf F}_k-\mathbf F_k$; reuse leaves the cached residual unchanged. The solver then uses $\mathbf v_k=\mathbf P_{\boldsymbol\theta}(\widehat{\mathbf F}_k;t_k,\mathbf c)$ in Equation~\ref{eq:flow-euler}. The first step runs the backbone to initialize the cache. At each subsequent step, the policy uses the current sampling state to choose whether to refresh or reuse the cached residual.

\subsection{Searchable Cache Policy Representation}

The policy observes sampling progress, local changes, and reuse
history (Table~\ref{tab:observations}).
SeaCache's noise-dependent filtering~\cite{chung2026seacache}
and BudCache's step-size-dependent error analysis~\cite{lei2026budcache}
inspire us to include the noise level and sampling step size.
TeaCache~\cite{liu2025teacache} measures timestep-modulated input
changes, DiCache~\cite{bu2025dicache} probes shallow-layer changes,
and EasyCache~\cite{zhou2025easycache} uses latent-input changes.
These methods inspire us to expose absolute and relative changes
in the latent and backbone input features, from which the agent
can construct additional signals.

We also include cache history, following MagCache's use of
consecutive-reuse limits~\cite{ma2025magcache}.
The observations record the number of consecutive reuse steps,
whether a cache is available, and the change in noise level since
the last refresh. This noise-level change captures the cumulative change in sigma since the last refresh.

A policy $\pi=(\mathbf g,d)$ consists of a signal extractor
$\mathbf g$ (\texttt{extract\_signals} in \texttt{signals.py})
and a decision function $d$ (\texttt{choose} in \texttt{updater.py}).
At sampling step $k$, the extractor uses the current and previous
tensors $\mathbf u_k=(\mathbf x_k,\mathbf F_k)$ and $\mathbf u_{k-1}$,
together with stored memory $S_k=(s_k,T_k)$, to compute scalar
signals $\mathbf z_k$. Here, $s_k$ stores scalar state and $T_k$
stores tensor history. The decision function then combines these
signals with the base observations $\mathbf o_k$
(Table~\ref{tab:observations}) to choose an action.
\par\vspace{-4pt}
\begin{equation}
\begin{aligned}
(\mathbf{z}_k,\widetilde S_k)
    &\leftarrow \mathbf{g}(\mathbf{u}_k,\mathbf{u}_{k-1},S_k),\\
(a_k,s_{k+1})
    &\leftarrow d(\mathbf{o}_k,\mathbf{z}_k,\widetilde s_k),\\
S_{k+1}
    &\leftarrow (s_{k+1},\widetilde T_k).
\end{aligned}
\label{eq:cache-policy}
\end{equation}
The extractor updates both scalar state and tensor history,
while the decision function updates the scalar state and returns
NEW or REUSE. The action determines whether to refresh or reuse
the cached residual in Equation~\ref{eq:cache-features}.
Memory is carried across sampling steps and reset at the start
of each sample.
For $\mathbf u\in\{\mathbf x,\mathbf F\}$, we define the change measurements as
\par\vspace{-4pt}
\[
\begin{aligned}
\Delta_a(\mathbf u_k)&=\operatorname{mean}|\mathbf u_k-\mathbf u_{k-1}|,\\
\Delta_r(\mathbf u_k)&=\frac{\Delta_a(\mathbf u_k)}{\operatorname{mean}|\mathbf u_{k-1}|}.
\end{aligned}
\]
\par\vspace{-4pt}
\begin{table}[t]
\centering
\normalfont
\caption{\textbf{The policy observes sampling progress, local changes, and reuse history.} }
    \vspace{-4pt}
\setlength{\tabcolsep}{3pt}
\begin{tabular}{@{}>{\raggedright\arraybackslash}p{.27\columnwidth}|>{\raggedright\arraybackslash}p{\dimexpr.73\columnwidth-2\tabcolsep-\arrayrulewidth\relax}@{}}
\toprule
\textbf{Group} & \textbf{Observations} \\
\midrule
Sampling progress & Noise level $\sigma_k$; step size $\sigma_k-\sigma_{k+1}$ \\
\midrule
Local changes & $\Delta_a(\mathbf x_k)$, $\Delta_r(\mathbf x_k)$;\newline $\Delta_a(\mathbf F_k)$, $\Delta_r(\mathbf F_k)$ \\
\midrule
Cache history & Noise distance $\sigma_{q_k}-\sigma_k$; consecutive reuse count; cache-availability Boolean \\
\bottomrule
\end{tabular}
\label{tab:observations}
\vspace{-10pt}
\end{table}

\subsection{LLM-Guided Policy Search}

\begin{figure}[!t]
\setlength{\intextsep}{0pt}
\captionsetup{hypcap=false}
\begin{algorithm}[H]
\caption{\textcolor{cvprblue!75!black}{Feedback-guided policy search}}
\label{alg:policy-search}
\setlength{\fboxsep}{2pt}
\colorbox{cvprblue!5}{\begin{minipage}{\dimexpr\columnwidth-2\fboxsep\relax}
\small
\raggedright
\algrenewcommand{\algorithmicindent}{1.2em}
\algrenewcommand{\algorithmicrequire}{\textcolor{cvprblue!75!black}{\textbf{Require:}}}
\algrenewcommand{\algorithmicensure}{\textcolor{cvprblue!75!black}{\textbf{Ensure:}}}
\algrenewcommand{\algorithmicfor}{\textcolor{cvprblue!75!black}{\textbf{for}}}
\algrenewcommand{\algorithmicwhile}{\textcolor{cvprblue!75!black}{\textbf{while}}}
\algrenewcommand{\algorithmicdo}{\textcolor{cvprblue!75!black}{\textbf{do}}}
\algrenewcommand{\algorithmicif}{\textcolor{cvprblue!75!black}{\textbf{if}}}
\algrenewcommand{\algorithmicthen}{\textcolor{cvprblue!75!black}{\textbf{then}}}
\algrenewcommand{\algorithmicelse}{\textcolor{cvprblue!75!black}{\textbf{else}}}
\algrenewcommand{\algorithmicend}{\textcolor{cvprblue!75!black}{\textbf{end}}}
\algrenewcommand{\alglinenumber}[1]{\textcolor{cvprblue!65!black}{\scriptsize#1:}}
\begin{algorithmic}[1]
\Require Interface $\mathcal I$, reference targets $\mathcal T$, limits $\mathcal E$, development and held-out prompts
\Ensure Frozen policies and held-out measurements
\State Initialize $\mathcal H$ with an evaluated all-NEW control
\For{each search round}
    \While{candidate slots and allowed attempts remain}
        \State Build context $\mathcal C$ from $\mathcal F\cup\mathcal Q$ and feedback
        \State Query the agent for diagnostics or candidate programs
        \If{an allowed diagnostic is requested}
            \State Return diagnostic results; continue this round
        \Else
            \State Validate and evaluate batch $\mathcal B$ on $\mathcal D_{\mathrm{dev}}$
            \State Record outcomes; update $\mathcal H$, $\mathcal F$, and $\mathcal Q$
        \EndIf
    \EndWhile
\EndFor
\State Select qualifying representatives, or record a fallback
\State Freeze each distinct representative; evaluate on held-out data
\end{algorithmic}
\end{minipage}}
\end{algorithm}
\vspace{-10pt}
\end{figure}

The agent uses feedback from previous evaluations to propose new
policies. We maintain an archive $\mathcal H$ containing submitted
programs, their measurements, and execution status. Before each
proposal call, we select two sets of completed policies from the
archive: the Pareto frontier
$\mathcal F=\operatorname{ND}(\mathcal H_{\mathrm{complete}})$
over quality metrics, NFE, and latency, and the qualifying set
$\mathcal Q$ that meets all quality and cost targets.

Their code and mean metrics are combined with the policy interface
$\mathcal I$, reference targets $\mathcal T$, and feedback
$\mathcal E$ to form the context $\mathcal C$.
The feedback includes resource limits, execution errors, and
diagnostic results. Given this context, the LLM
$p_{\boldsymbol\phi}$ proposes a batch of candidate policies
$\mathcal B$, with change descriptions, evidence, and hypotheses.
We evaluate the candidates on the development set
$\mathcal D_{\mathrm{dev}}$ and add the results to the archive:
\par\vspace{-4pt}
\begin{equation}
\begin{aligned}
\mathcal C &\leftarrow \operatorname{Pack}(\mathcal I,\mathcal T,
  \mathcal F\cup\mathcal Q,\mathcal E),\\
\mathcal B &\sim p_{\boldsymbol\phi}(\,\cdot\mid\mathcal C),\\
\mathcal H &\leftarrow \mathcal H\cup
  \operatorname{Evaluate}_{\mathcal D_{\mathrm{dev}}}(\mathcal B).
\end{aligned}
\label{eq:agent-search}
\end{equation}
\par\vspace{-4pt}
\noindent Full search prompts for the three backbones are provided in
Supplementary Material~\ref{app:search-prompts}.

Within each search round, the agent can inspect trajectories and
observations, read per-sample metrics, design a new probe, and
add or refine signals. Trajectories record observations, extracted
signals, and refresh/reuse decisions at each sampling step.
Per-sample metrics show how a policy performs on individual
prompts beyond its mean scores. When more information is needed,
the agent can write a tensor probe to collect additional statistics
by replaying a selected policy with its decisions unchanged.
Table~\ref{tab:agent-activity} records when these activities occur.

Each round may involve multiple agent calls, allowing the agent
to inspect diagnostic results or evaluation feedback before
submitting further candidates. We update $\mathcal F$ and
$\mathcal Q$ as new evaluation results enter the archive.
Algorithm~\ref{alg:policy-search} summarizes the search loop.

\subsection{Evaluation and Policy Selection}
\label{sec:policy-selection}

Following prior caching evaluations~\cite{bu2025dicache,chung2026seacache},
we measure fidelity using PSNR, SSIM, and LPIPS against full-inference
outputs generated with the same prompts and seeds.
For images, we also measure prompt alignment and preference using
CLIPScore and ImageReward. We measure computational cost using
NFE and generation latency.

To guide policy proposals and selection, we assign each policy
$\pi$ an aggregate score $\bar J(\pi)$, averaged over the development
samples with valid scores (index set $\mathcal{I}_\pi$). The per-sample score $J_i$ combines quality
metrics with NFE:

\par\vspace{-4pt}
\[
\begin{aligned}
Q_i &= \mathrm{PSNR}_i+100(\mathrm{SSIM}_i+1-\mathrm{LPIPS}_i),\\
J_i^{\mathrm{vid}} &= \frac{\sqrt{\mathrm{NFE}_i}}{Q_i},\\
J_i^{\mathrm{img}} &= \frac{\sqrt{\mathrm{NFE}_i}}
 {Q_i+\mathrm{CLIPScore}_i+100\,\mathrm{ImageReward}_i},\\
\bar J(\pi) &= \frac{1}{|\mathcal{I}_\pi|}\sum_{i\in\mathcal{I}_\pi}J_i(\pi).
\end{aligned}
\]
\par\vspace{-4pt}
\noindent Lower values of $\bar J$ indicate a better balance
between quality and speed. Appendix~\ref{app:ranking-score} gives the
rules for valid scores and aggregation.

After search, we select policies from the
qualifying set $\mathcal Q$ using mean development-set metrics.
For images, we select the policies with the highest CLIPScore,
highest ImageReward, lowest LPIPS, lowest NFE, and lowest
$\bar J$. For videos, we select those with the lowest LPIPS,
lowest latency, and lowest $\bar J$. Each criterion selects one
policy, and the same policy may represent multiple criteria.
If $\mathcal Q$ is empty, we select from all completed
agent-proposed policies and report that no policy met all targets.
Each distinct representative is frozen and evaluated on the
held-out set.

%% file: 3_exp.tex
\section{Experiments}

\subsection{Experimental Setup}
\label{sec:implementation}

\paragraph{Models and datasets.}
We study image generation with
Qwen-Image-2.1~\cite{qwenimage21} (September 2026) and
FLUX3-Image-Klein-Base~\cite{bfl2026flux3imageklein}
(October 2026), and video generation with Wan2.1-T2V-1.3B~\cite{wan2025} (February 2025).
For each image backbone, we search policies on 30 DrawBench~\cite{saharia2022imagen}
development prompts and evaluate them on 170 held-out prompts.
For Wan2.1-1.3B, we use 124 VBench~\cite{huang2024vbench} development prompts sampled
proportionally across 16 dimensions and 820 held-out prompts.
We further evaluate the frozen Qwen policy on 800
GenEval~2 prompts~\cite{kamath2025geneval2} and transfer
the frozen FLUX3 policy to FLUX.1-dev~\cite{bfl2024flux1dev} using the same
170 held-out DrawBench prompts.

\paragraph{Evaluation metrics.}
Following prior caching studies~\cite{liu2025teacache,
bu2025dicache,ma2025magcache,chung2026seacache}, we evaluate
fidelity using PSNR, SSIM~\cite{wang2004ssim}, and
LPIPS~\cite{zhang2018lpips} against full-computation outputs generated with the same prompt and seed. These metrics capture pixel-level accuracy, structural similarity and perceptual similarity.
On DrawBench, we additionally report CLIPScore~\cite{hessel2021clipscore} for prompt--image alignment and ImageReward~\cite{xu2023imagereward} for predicted human preference, following their use in diffusion acceleration
evaluation~\cite{aggarwal2026ecad}. For efficiency, we report NFE, TFLOPs, latency and speedup over full computation.

\paragraph{Baselines.}

On Qwen-Image-2.1 and FLUX3-Image-Klein-Base, we reproduce
TeaCache~\cite{liu2025teacache}, DiCache~\cite{bu2025dicache},
SeaCache~\cite{chung2026seacache}, and
MagCache~\cite{ma2025magcache} under our generation and
evaluation settings.
On Wan2.1-T2V-1.3B, we reproduce TeaCache, DiCache, and SeaCache,
and include published results for
MagCache-slow~\cite{ma2025magcache},
NaviCache-mid~\cite{lv2026navicache}, and
ERTACache~\cite{peng2026ertacache}.

We configure each backbone using threshold values reported in prior work~\cite{chen2026sortblock,bu2025dicache,chung2026seacache}.
Some established thresholds are unsuitable for the newer backbones in our evaluation. Therefore, we also explore thresholds on the development set to compare quality under controlled computational budgets, following prior evaluation protocols~\cite{chung2026seacache,zhao2026bag}.
In the order TeaCache, DiCache, and SeaCache, the thresholds are $(0.08,0.40,0.30)$ for Qwen-Image-2.1, $(0.30,0.10,0.30)$ for both FLUX3-Image-Klein-Base and FLUX.1-dev, and $(0.08,0.10,0.27)$ for Wan2.1-T2V-1.3B.
We set DiCache's warmup ratio to $0.2$ and use a one-block probe configuration~\cite{bu2025dicache}.
MagCache uses a threshold of $0.06$ for both Qwen-Image-2.1 and FLUX3-Image-Klein-Base, with $(K,\texttt{retention\_ratio})=(5,0.1)$ and $(3,0.2)$, respectively. On FLUX.1-dev, DPCache uses $K=25$. For the search-based comparisons in Table~\ref{tab:flux1-search-comparison}, we use the released schedules for BudCache~\cite{lei2026budcache} and ECAD Fast~\cite{aggarwal2026ecad}.

\paragraph{Generation and timing.}
Qwen and FLUX3 generate $1024\times1024$ images using
40 and 50 sampling steps, with guidance scales of 1 and 4. Wan generates 81-frame videos at $832\times480$ and 16 FPS using 50 UniPC~\cite{zhao2023unipc} steps, CFG 6 and shift 8. All models run on H100 GPUs with batch size one per GPU
and official inference precision. Latency covers prompt processing, sampling, cache/policy computation and VAE decoding.

\paragraph{Search settings.}
Unless specified in an ablation, we use \texttt{GPT-Astra-high}
for nine search rounds with 50 candidate slots: ten in the first
round and five in each subsequent round.
We evaluate candidates and select policies using only development
prompts. Selected policies are frozen before held-out evaluation.
Additional details are provided in Supplementary Material~\ref{app:experiment-settings}.

\input{tables/main-results}

\subsection{Main Results}
\label{sec:main-results}
\paragraph{Image generation.}
Table~\ref{tab:quantitative-comparison-a} compares the image caching methods, ranking both AutoCache variants. Single reports all held-out metrics for one policy selected on the development set, whereas Best reports the best held-out mean per metric across the policies selected on that set; its values need not come from one executable policy. On Qwen-Image-2.1, the single-policy AutoCache result achieves a $3.14\times$ speedup and outperforms all four baselines in PSNR, SSIM, and LPIPS.
Compared with MagCache, the fastest baseline, AutoCache reduces latency from 2.95 to 2.81\,s per image, improves PSNR from 25.60 to 29.43 and lowers LPIPS from 0.095 to 0.070. The methods are closer on prompt alignment and image preference. AutoCache has the highest CLIPScore, while SeaCache has the highest ImageReward. Figure~\ref{fig:overview}(c) further compares PSNR--speedup trade-offs on Qwen-Image-2.1.
AutoCache achieves higher PSNR than SeaCache at comparable speedups. For example, AutoCache reaches 31.52\,dB at $2.97\times$ speedup, compared with SeaCache's 28.86\,dB at $2.82\times$, improving both fidelity and speed.

On FLUX3-Image-Klein-Base, the single-policy AutoCache result again exceeds all baselines on the three fidelity metrics and achieves a $1.99\times$ speedup. Compared with SeaCache, AutoCache improves PSNR from 31.92 to 32.80\,dB and SSIM from 0.971 to 0.978. It also reduces LPIPS from 0.021 to 0.018. AutoCache achieves the highest ImageReward (0.816) and ranks second in CLIPScore (32.17).

The per-metric best results across the selected Qwen policies reach 31.48\,dB PSNR, 0.953 SSIM, 0.049 LPIPS, and a $3.38\times$ speedup. On FLUX3, the corresponding best results reach 32.80\,dB PSNR, 0.978 SSIM, 0.018 LPIPS, and a $2.58\times$ speedup. Together, these results show that AutoCache discovers policies with complementary strengths, offering further fidelity gains or greater acceleration beyond the single-policy results.

\paragraph{Video generation.}
Table~\ref{tab:quantitative-comparison-b} compares video caching methods on Wan2.1-T2V-1.3B.
AutoCache Single achieves a $2.34\times$ speedup while outperforming all six baselines on PSNR, SSIM, and LPIPS.
Compared with SeaCache, which has the highest baseline PSNR and SSIM, AutoCache improves PSNR from 24.47 to 27.29\,dB and SSIM from 0.846 to 0.896, while increasing speedup from $2.15\times$ to $2.34\times$.
Its LPIPS of 0.065 also improves upon NaviCache-mid's 0.084, the lowest baseline value.

Across the selected policies, the best results further reach 28.74\,dB PSNR, 0.917 SSIM, and 0.050 LPIPS, with a maximum speedup of $2.45\times$.
The policy set thus provides additional fidelity gains beyond the single-policy result and achieves a higher maximum speedup.

\paragraph{Comparison with other search-based caching methods.}
To assess whether agent-designed caching improves image fidelity over existing schedule-search methods, we ran two independent AutoCache searches on FLUX.1-dev. We used 28 sampling steps for the comparison with BudCache and 20 for ECAD Fast, matching their released schedules. In each setting, we searched on 30 DrawBench development prompts and evaluated the selected policy and the baseline on 170 held-out prompts (Table~\ref{tab:flux1-search-comparison}).

At 28 steps and the same 10 NFE as BudCache, AutoCache achieved lower LPIPS and higher SSIM and ImageReward, while BudCache achieved slightly higher PSNR. At 20 steps, AutoCache improved all three reference-fidelity metrics over ECAD Fast, raising PSNR from 13.21 to 22.37\,dB. ECAD Fast achieved higher ImageReward.

\begin{figure*}[tp]
   \centering
   \includegraphics[width=\textwidth]{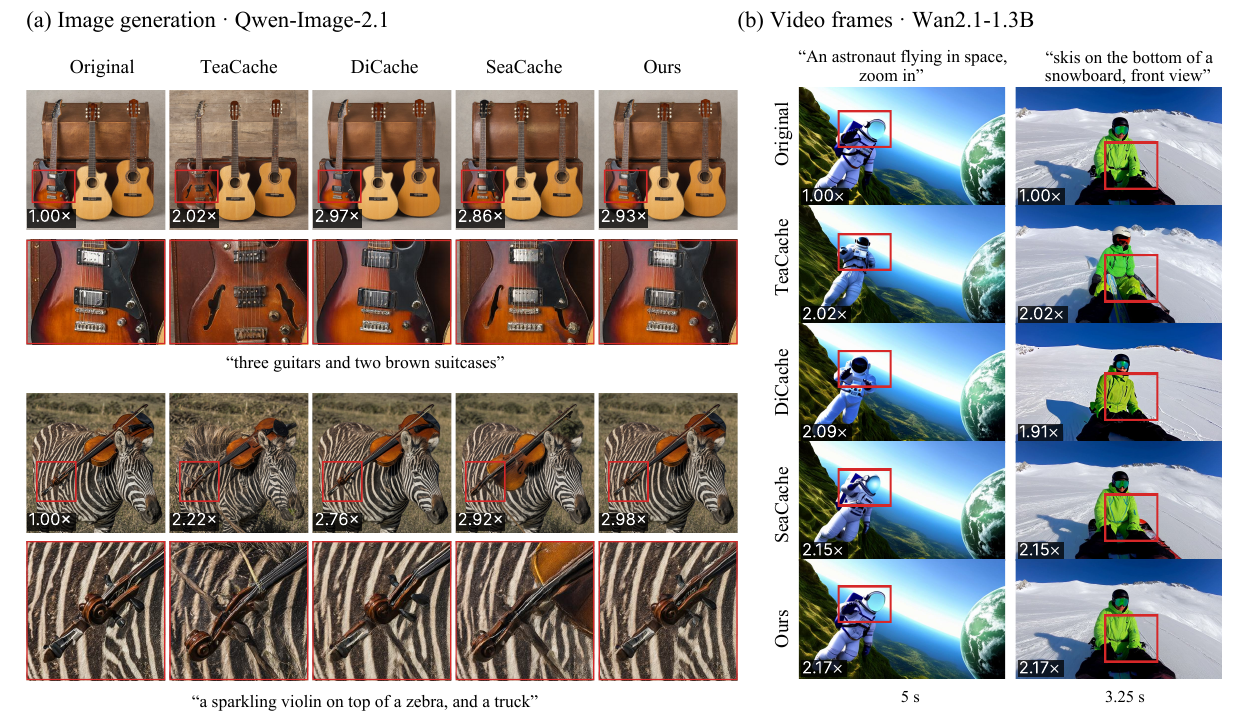}
    \par
    \captionsetup{skip=2pt}
   \caption{\textbf{Qualitative comparisons on image generation and selected video frames.} Red boxes highlight corresponding regions and details. Labels in the corner show per-example speedup.}
   \label{fig:cache-qualitative}
 \vspace{-10pt}
 \end{figure*}

\paragraph{Qualitative comparison.}
Figure~\ref{fig:cache-qualitative} compares Qwen-Image-2.1 outputs on GenEval~2 and Wan2.1-T2V-1.3B frames on VBench.
In the image examples, AutoCache preserves the arrangement of the guitars and suitcases, as well as the violin shape and zebra stripes.
In the video examples, AutoCache retains the astronaut's helmet shape and the skier's clothing details, achieving a $2.17\times$ speedup in both cases.
Together, these examples illustrate how the selected policies preserve scene structure and local appearance while reducing generation time.

\FloatBarrier
\begin{table*}[!t]
  \centering
  \small
  \setlength{\tabcolsep}{2pt}
  \renewcommand{\arraystretch}{1.1}
\caption{\textbf{Feedback and custom signals improve fidelity; observations and stronger targets change the trade-off.}
(a) Ablations of evaluation feedback, predefined latent/feature observations, and custom signals.
In (b), main values are achieved AutoCache scores; subscripts show the
target supplied to the search agent, taken from measured TeaCache/SeaCache scores.``Manual'' uses manually specified targets. Bold marks the best achieved results per panel. (c) \textbf{The frozen FLUX3 policy achieves the highest fidelity on FLUX.1-dev at 50 steps.} (d) \textbf{The frozen Qwen policy improves fidelity and speed on GenEval~2.}}
    \vspace{-4pt}
  \label{tab:qwen_search_ablation}
  \label{tab:qwen_baseline_sensitivity}
  \label{tab:policy-transfer}
  \label{tab:qwen-geneval2}
\begin{minipage}[t]{0.49\textwidth}
  \vspace{0pt}
  \centering
  \textbf{(a) Feedback and observations}\par\smallskip
\begin{tabular}{@{}>{\raggedright\arraybackslash}m{\dimexpr.375\linewidth-\tabcolsep\relax}
    >{\raggedleft\arraybackslash}m{\dimexpr.155\linewidth-2\tabcolsep\relax}
    >{\raggedleft\arraybackslash}m{\dimexpr.155\linewidth-2\tabcolsep\relax}
    >{\raggedleft\arraybackslash}m{\dimexpr.165\linewidth-2\tabcolsep\relax}|
    >{\raggedleft\arraybackslash}m{\dimexpr.15\linewidth-\tabcolsep-\arrayrulewidth\relax}@{}}
    \toprule
    \textbf{Variant} & \textbf{PSNR \boldmath$\uparrow$}
      & \textbf{SSIM \boldmath$\uparrow$} & \textbf{LPIPS \boldmath$\downarrow$}
      & \textbf{NFE \boldmath$\downarrow$} \\
    \midrule
    \mbox{w/o observations}
      & 27.46 & \textbf{0.930} & 0.071 & 12.17 \\
    \addlinespace[2pt]
    \mbox{w/o evaluation feedback}
      & 27.56 & 0.919 & 0.082 & 13.00 \\
    \addlinespace[2pt]
    \mbox{w/o custom signals}
      & 28.97 & 0.926 & 0.073 & \textbf{12.02} \\
    \midrule
    \rowcolor{gray!12}
    \textbf{AutoCache (Ours)} & \textbf{29.43} & 0.929 & \textbf{0.070} & 12.38 \\
    \bottomrule
  \end{tabular}
\end{minipage}\hfill
\begin{minipage}[t]{0.49\textwidth}
  \vspace{0pt}
  \centering
  \textbf{(b) Reference targets}\par\smallskip
\setlength{\tabcolsep}{1.5pt}
\begin{tabular}{@{}>{\raggedright\arraybackslash}m{\dimexpr.32\linewidth-\tabcolsep\relax}
    >{\raggedright\arraybackslash}m{\dimexpr.155\linewidth-2\tabcolsep\relax}
    >{\raggedright\arraybackslash}m{\dimexpr.185\linewidth-2\tabcolsep\relax}
    >{\raggedright\arraybackslash}m{\dimexpr.185\linewidth-2\tabcolsep\relax}|
    >{\raggedright\arraybackslash}m{\dimexpr.155\linewidth-\tabcolsep-\arrayrulewidth\relax}@{}}
        \toprule
        \textbf{Target source} & \textbf{PSNR \boldmath$\uparrow$}
          & \textbf{SSIM \boldmath$\uparrow$} & \textbf{LPIPS \boldmath$\downarrow$}
          & \textbf{NFE \boldmath$\downarrow$} \\
        \midrule
        \mbox{No numerical targets} & 26.24 & 0.919 & 0.088 & 14.00 \\
        TeaCache~\cite{liu2025teacache}
          & \mbox{22.98\textsubscript{\textcolor{black}{18.67}}}
          & \mbox{0.863\textsubscript{\textcolor{black}{0.775}}}
          & \mbox{0.158\textsubscript{\textcolor{black}{0.301}}}
          & \mbox{11.92\textsubscript{\textcolor{black}{13.70}}} \\
        SeaCache~\cite{chung2026seacache}
          & \mbox{30.20\textsubscript{\textcolor{black}{28.86}}}
          & \mbox{0.936\textsubscript{\textcolor{black}{0.927}}}
          & \mbox{0.067\textsubscript{\textcolor{black}{0.077}}}
          & \mbox{\textbf{11.77}\textsubscript{\textcolor{black}{13.06}}} \\
        Manual
          & \mbox{\textbf{31.48}\textsubscript{\textcolor{black}{32.00}}}
          & \mbox{\textbf{0.953}\textsubscript{\textcolor{black}{0.950}}}
          & \mbox{\textbf{0.049}\textsubscript{\textcolor{black}{0.050}}}
          & \mbox{13.00\textsubscript{\textcolor{black}{12.00}}} \\
        \bottomrule
    \end{tabular}
\par\smallskip
  {\footnotesize\raggedright
  ``No numerical targets'' retains qualitative improvement instructions but omits explicit numerical targets for quality and computational cost. This row has no target subscripts.\par}
\end{minipage}
\par\smallskip
\par\smallskip
\raisebox{0pt}[0pt][0pt]{%
\begin{minipage}[b]{0.49\textwidth}
  \vspace{0pt}
  \centering
  \sbox0{\textbf{(c) Model transfer: FLUX3 (5.6B) $\boldsymbol{\to}$ FLUX.1-dev (12B)}}
  \ifdim\wd0>\linewidth
    \resizebox{\linewidth}{!}{\usebox0}%
  \else
    \usebox0%
  \fi\par\smallskip
\begin{tabular}[b]{@{}>{\raggedright\arraybackslash}m{\dimexpr.30\linewidth-\tabcolsep\relax}
    >{\raggedleft\arraybackslash}m{\dimexpr.17\linewidth-2\tabcolsep\relax}
    >{\raggedleft\arraybackslash}m{\dimexpr.16\linewidth-2\tabcolsep\relax}
    >{\raggedleft\arraybackslash}m{\dimexpr.17\linewidth-2\tabcolsep\relax}|
    >{\raggedleft\arraybackslash}m{\dimexpr.20\linewidth-\tabcolsep-\arrayrulewidth\relax}@{}}
        \toprule
        \textbf{Method} & \textbf{PSNR \boldmath$\uparrow$} & \textbf{SSIM \boldmath$\uparrow$} & \textbf{LPIPS \boldmath$\downarrow$} & \textbf{Speedup \boldmath$\uparrow$} \\
        \midrule
        TeaCache~\cite{liu2025teacache} & 19.90 & 0.755 & 0.162 & $1.91\times$ \\
        DPCache~\cite{cui2026dpcache} & 22.97 & 0.828 & 0.106 & $1.81\times$ \\
        SeaCache~\cite{chung2026seacache} & 25.74 & 0.877 & 0.070 & $\mathbf{2.28}\times$ \\
        DiCache~\cite{bu2025dicache} & \underline{29.12} & \underline{0.923} & \underline{0.043} & $\underline{2.01}\times$ \\
        \midrule
        \rowcolor{gray!12}
        \textbf{AutoCache (Ours)} & \textbf{31.64} & \textbf{0.949} & \textbf{0.026} & $1.96\times$ \\
        \bottomrule
    \end{tabular}
\end{minipage}}\hfill
\begin{minipage}[b]{0.49\textwidth}
  \vspace{0pt}
  \centering
  \textbf{(d) Benchmark transfer: DrawBench $\boldsymbol{\to}$ GenEval~2}\par\smallskip
\begin{tabular}[b]{@{}>{\raggedright\arraybackslash}m{\dimexpr.30\linewidth-\tabcolsep\relax}
    >{\raggedleft\arraybackslash}m{\dimexpr.17\linewidth-2\tabcolsep\relax}
    >{\raggedleft\arraybackslash}m{\dimexpr.16\linewidth-2\tabcolsep\relax}
    >{\raggedleft\arraybackslash}m{\dimexpr.17\linewidth-2\tabcolsep\relax}|
    >{\raggedleft\arraybackslash}m{\dimexpr.20\linewidth-\tabcolsep-\arrayrulewidth\relax}@{}}
        \toprule
        \textbf{Method} & \textbf{PSNR \boldmath$\uparrow$} & \textbf{SSIM \boldmath$\uparrow$} & \textbf{LPIPS \boldmath$\downarrow$} & \textbf{Speedup \boldmath$\uparrow$} \\
        \midrule
        DiCache~\cite{bu2025dicache} & \underline{26.82} & \underline{0.887} & \underline{0.112} & $2.77\times$ \\
        SeaCache~\cite{chung2026seacache} & 25.72 & 0.884 & 0.115 & $\underline{2.96}\times$ \\
        \midrule
        \rowcolor{gray!12}
        \textbf{AutoCache (Ours)} & \textbf{27.50} & \textbf{0.906} & \textbf{0.091} & $\mathbf{3.02}\times$ \\
        \bottomrule
    \end{tabular}
\end{minipage}

\par\medskip
\begingroup
\normalsize
  \centering
  \begin{minipage}[t]{0.66\textwidth}
    \vspace{0pt}
    \includegraphics[width=\linewidth,trim=0 12bp 0 0,clip]{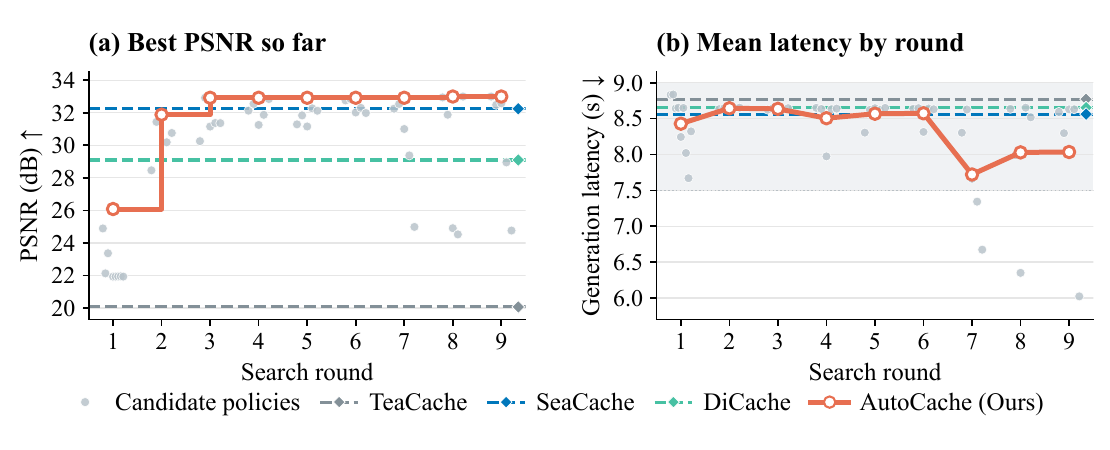}
  \end{minipage}\hfill
  \begin{minipage}[t]{0.32\textwidth}
    \vspace{0pt}
    \includegraphics[width=\linewidth]{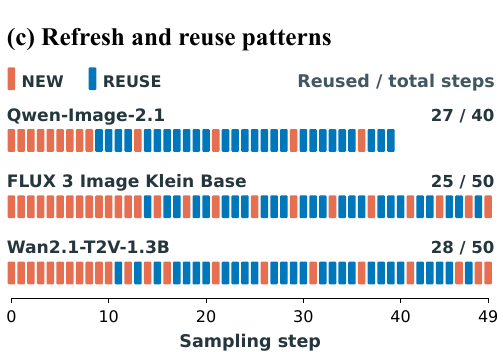}
  \end{minipage}
  \par
  \captionsetup{skip=3pt}
  \captionof{figure}{\textbf{Later rounds improve fidelity at similar latency and explore faster policies.} Search progress on FLUX3-Klein-Base show (a) the highest mean PSNR found so far and (b) mean candidate latency per round. (c) Recorded decisions for one sample per backbone: orange marks refresh (\texttt{NEW}), blue cache reuse (\texttt{REUSE}).}
  \label{fig:cache-search}
  \label{fig:cache-actions}
\endgroup
\vspace{-10pt}
\end{table*}

\subsection{Ablation Studies}
\label{sec:ablation}

We examine the effects of predefined observations, evaluation feedback,
custom signals, reference targets, and the choice of search agent.
For the Qwen-Image-2.1 ablations in Table~\ref{tab:qwen_search_ablation}(a,b),
we select the policy minimizing $\bar J$ within the final candidate pool.

\paragraph{Feedback, observations, and custom signals.}
Table~\ref{tab:qwen_search_ablation}(a) isolates the effects of evaluation
feedback, predefined latent/feature observations, and custom signals.
The observation ablation removes four predefined latent/feature-change
observations while retaining access to raw tensors. The feedback ablation
postpones candidate evaluation and diagnostics until all proposals are
submitted. The custom-signal ablation fixes \texttt{signals.py} to its initial
implementation, retains all nine predefined observations, and allows the
agent to edit only \texttt{updater.py}.

According to the result, evaluation feedback improves all three fidelity metrics, raising PSNR
from 27.56 to 29.43\,dB and reducing mean NFE from 13.00 to 12.38.
Providing the latent/feature observations improves PSNR and LPIPS,
with a small decrease in SSIM from 0.930 to 0.929.
Allowing custom signals improves all three fidelity metrics, raising
PSNR from 28.97 to 29.43\,dB while increasing mean NFE from 12.02 to 12.38.

\suppressfloats[t]
\raggedbottom
\begin{table}[t]
\centering
  \captionsetup{justification=raggedright,singlelinecheck=false}
  \caption{\textbf{DeepSeek-V4-Pro underperforms GPT-Astra-high on Wan2.1-T2V-1.3B.} Random REUSE 70\% reuses the cache with probability 0.7 at each  step.}
    \vspace{-4pt}
  \label{tab:wan_search_agent}
  \small
  \setlength{\tabcolsep}{2pt}
  \setlength{\aboverulesep}{0pt}
  \setlength{\belowrulesep}{0pt}
  \setlength{\cmidrulesep}{0pt}
  \begin{tabular*}{\columnwidth}{@{\extracolsep{\fill}}lccc|c@{}}
    \toprule
    \textbf{Search agent}
      & \textbf{PSNR \boldmath$\uparrow$}
      & \textbf{SSIM \boldmath$\uparrow$}
      & \textbf{LPIPS \boldmath$\downarrow$}
      & \textbf{NFE \boldmath$\downarrow$}\\
    \midrule
    \multicolumn{5}{l}{\textbf{Qwen-Image-2.1}} \\
    \midrule
    \textcolor{gray}{Random REUSE 70\%} & \textcolor{gray}{18.76} & \textcolor{gray}{0.745} & \textcolor{gray}{0.315} & \textcolor{gray}{12.52} \\
    \hline
    \texttt{GPT-Astra-high}  & 29.43 & 0.929 & 0.070 & \textbf{12.38} \\
    \hline
    \texttt{DeepSeek-V4-Pro} & \textbf{29.80} & \textbf{0.936} & \textbf{0.062} & 12.95 \\
    \midrule
    \multicolumn{5}{l}{\textbf{Wan2.1-T2V-1.3B}} \\
    \midrule
    \texttt{GPT-Astra-high}  & \textbf{27.29} & \textbf{0.886} & \textbf{0.065} & \textbf{44.24} \\
    \hline
    \texttt{DeepSeek-V4-Pro} & 23.75 & 0.836 & 0.115 & 50.00 \\
    \bottomrule
  \end{tabular*}
\vspace{-6pt}
\end{table}

\paragraph{Reference targets.}
Table~\ref{tab:qwen_baseline_sensitivity}(b) examines how numerical reference targets influence policy search.
With TeaCache~\cite{liu2025teacache} targets, the selected policy surpasses all four targets but achieves lower fidelity than the policy found without numerical targets. Using SeaCache~\cite{chung2026seacache} targets improves both fidelity and NFE over these two settings. Manual targets further increase PSNR to 31.48\,dB, while NFE rises from 11.77 to 13.00.
These results show that surpassing a reference target alone does not imply a better policy. The choice of targets helps shape the search outcome, with more demanding fidelity targets encouraging higher-quality solutions.

\begin{table}[t]
\centering
\caption{\textbf{Activities across search rounds
on Wan2.1-T2V-1.3B.}}
    \vspace{-4pt}
  \label{tab:agent-activity}
  \begin{tabular*}{\columnwidth}{@{\extracolsep{\fill}}ll@{}}
    \toprule
    \textbf{Agent activity} & \textbf{Search rounds} \\
    \midrule
    \addlinespace[2pt]
    Inspect trajectories/observations & 1, 2, 3, 4, 5, 6, 7, 8, 9 \\
    Read per-sample metrics & 1, 2, 3, 4, 5, 6, 7, 8, 9 \\
    Design a new probe & 1, 5, 7 \\
    Add or refine signals & 3, 5, 8 \\
    \bottomrule
  \end{tabular*}
\vspace{-10pt}
\end{table}

\paragraph{Choice of search agent.}
Table~\ref{tab:wan_search_agent} tests whether the policy outcomes depend on the LLM performing the search, keeping the search budget and qualification criteria fixed. On Qwen-Image-2.1, \texttt{DeepSeek-V4-Pro} achieves higher fidelity than \texttt{GPT-Astra-high}, but its policy uses more NFE (12.95 versus 12.38). On Wan2.1-T2V-1.3B, \texttt{GPT-Astra-high} achieves better PSNR, SSIM, and LPIPS with fewer evaluations: PSNR is 27.29 versus 23.75\,dB and NFE is 44.24 versus 50.00. The comparison therefore favors different agents for image fidelity and video quality--cost under these settings.

\flushbottom
\subsection{Policy Transfer}
\label{sec:policy-transfer}
We evaluate the frozen Qwen policy on a different benchmark and a frozen FLUX policy on a larger backbone.

\paragraph{Cross-benchmark transfer.}
Table~\ref{tab:qwen-geneval2}(d) evaluates the frozen Qwen policy discovered on DrawBench on 800 GenEval~2 prompts~\cite{kamath2025geneval2}, retaining 40 steps, guidance scale one and $1024\times1024$ resolution. We rerun DiCache and SeaCache on the same prompt--seed pairs and measure fidelity to matched full-computation outputs. AutoCache outperforms DiCache and SeaCache on all three fidelity metrics and speedup: PSNR reaches 27.50\,dB, compared with 26.82 and 25.72\,dB, and speedup reaches $3.02\times$, compared with $2.77\times$ and $2.96\times$. These results show that the frozen policy retains its fidelity and efficiency advantages on a new benchmark.

\paragraph{Cross-model transfer.}
Table~\ref{tab:policy-transfer}(c) evaluates the frozen policy
discovered on FLUX3-Image-Klein-Base (5.6B, $1024\times1024$)
on FLUX.1-dev (12B, $256\times256$). We use
170 DrawBench prompts, 50 sampling steps and guidance scale 5.
AutoCache achieves the highest fidelity across all three metrics,
with PSNR 31.64\,dB, SSIM 0.949 and LPIPS 0.026, at a
$1.96\times$ speedup, while SeaCache achieves the highest speedup
among these methods. These results show that the discovered
policy remains effective when transferred to a larger backbone
at a different resolution.

\subsection{Search Process Analysis}
\label{sec:search-analysis}

To understand how the agent reaches the selected policies, we inspect search progress, recorded cache decisions, and diagnostic activities, then summarize the offline cost.

\paragraph{Search progress.}
Figure~\ref{fig:cache-search}(a,b) shows complementary progress in fidelity and efficiency on FLUX3-Klein-Base.
By round three, the best PSNR exceeds all baselines, while mean candidate latency remains near baseline levels through round six. Round seven then explores substantially cheaper candidates, reducing mean latency to approximately 7.7\,s.
These complementary trends highlight the value of continued search: retaining high-fidelity solutions while exploring lower-cost alternatives.

\paragraph{Policy decisions and agent activities.}
Figure~\ref{fig:cache-actions}(c) shows recorded NEW/REUSE
decisions for one sample per backbone. All three policies begin with consecutive refreshes, then interleave refresh and reuse at different sampling steps.
Table~\ref{tab:agent-activity} summarizes the agent's activities
during the Wan2.1-T2V-1.3B search. It inspects trajectories,
observations, and per-sample metrics in every round, designs
probes in rounds 1, 5, and 7, and revises signals in rounds
3, 5, and 8. These activities show that diagnosis and signal
design continue into later rounds alongside regular inspection
of evaluation results.

\paragraph{Offline search cost.}
Supplementary Material~\ref{app:offline-search} reports search time, token consumption, and agent response times for the Qwen-Image-2.1 ablations and search agents.
Providing latent/feature observations reduces search time and token consumption, while evaluation feedback increases them.
Feedback-guided search incurs greater offline cost while discovering policies with better fidelity and lower generation NFE.


%% file: tables/main-results.tex
\begin{table*}[!tp]
    \centering
    \small
    \setlength{\tabcolsep}{3.25pt}
    \caption{\textbf{AutoCache variants improve reference fidelity on both image backbones.} All baseline results are our reruns on the listed backbones. Single reports one policy's results; Best reports the best metric across all the selected policies. Bold and underline mark the best and second-best distinct values per backbone; Original rows are excluded from ranking.}
    \vspace{-4pt}
    \label{tab:quantitative-comparison}
    \label{tab:quantitative-comparison-a}
    \setlength{\aboverulesep}{0pt}
    \setlength{\belowrulesep}{0pt}
    \setlength{\cmidrulesep}{0pt}
    \begin{tabular}{lrrrrr|rrrc}
        \toprule
        & \multicolumn{3}{c}{\textbf{Reference fidelity}} & \multicolumn{2}{c|}{\textbf{Prompt/preference}} & \multicolumn{4}{c}{\textbf{Generation cost}} \\
        \cmidrule(lr){2-4}\cmidrule(lr){5-6}\cmidrule(l){7-10}
        \textbf{Method} & \textbf{LPIPS \boldmath$\downarrow$} & \textbf{SSIM \boldmath$\uparrow$} & \textbf{PSNR \boldmath$\uparrow$} & \textbf{CLIPS. \boldmath$\uparrow$} & \textbf{ImageR. \boldmath$\uparrow$} & \textbf{NFE \boldmath$\downarrow$} & \textbf{TFLOPs \boldmath$\downarrow$} & \textbf{Speedup \boldmath$\uparrow$} & \textbf{Latency (s) \boldmath$\downarrow$} \\
        \hline
        \multicolumn{10}{l}{\rule{0pt}{\dimexpr\ht\strutbox+2pt\relax}\textbf{Qwen-Image-2.1}(September 2026)} \\
        \hline
        \textcolor{gray}{Original (40 steps)} & \textcolor{gray}{0.000} & \textcolor{gray}{1.000} & \textcolor{gray}{$\infty$} & \textcolor{gray}{31.47} & \textcolor{gray}{0.662} & \textcolor{gray}{40.00} & \textcolor{gray}{2,641} & \textcolor{gray}{$1.0\times$} & \textcolor{gray}{8.82} \\
        \rule{0pt}{\dimexpr\ht\strutbox+2pt\relax}TeaCache (CVPR~25)~\cite{liu2025teacache} & 0.223 & 0.812 & 20.05 & 31.21 & 0.542 & 18.43 & 1,255 & $2.13\times$ & 4.15 \\
        MagCache (NeurIPS~25)~\cite{ma2025magcache} & 0.095 & 0.909 & 25.60 & 31.27 & 0.619 & 13.00 & 878 & $2.99\times$ & 2.95 \\
        DiCache (ICLR~26)~\cite{bu2025dicache} & 0.096 & 0.907 & 28.76 & \underline{31.52} & 0.664 & 12.69 & 893 & $2.81\times$ & 3.14 \\
        SeaCache (CVPR~26)~\cite{chung2026seacache} & 0.083 & 0.919 & 27.89 & \underline{31.52} & \textbf{0.680} & 12.95 & 859 & $2.85\times$ & 3.10 \\
        \hline
        \rowcolor{gray!8}
        \rule{0pt}{\dimexpr\ht\strutbox+2pt\relax}\textbf{AutoCache\textsubscript{Single} (Ours)} & \underline{0.070} & \underline{0.929} & \underline{29.43} & \textbf{31.54} & \underline{0.670} & \underline{12.38} & \underline{787} & $\underline{3.14}\times$ & \underline{2.81} \\
        \rowcolor{gray!8}
        \textbf{AutoCache\textsubscript{Best} (Ours)} & \textbf{0.049} & \textbf{0.953} & \textbf{31.48} & \textbf{31.54} & \underline{0.670} & \textbf{11.37} & \textbf{733} & $\mathbf{3.38}\times$ & \textbf{2.61} \\
        \hline
        \multicolumn{10}{l}{\rule{0pt}{\dimexpr\ht\strutbox+2pt\relax}\textbf{FLUX3-Image-Klein-Base}(October 2026)} \\
        \hline
        \textcolor{gray}{Original (50 steps)} & \textcolor{gray}{0.000} & \textcolor{gray}{1.000} & \textcolor{gray}{$\infty$} & \textcolor{gray}{32.09} & \textcolor{gray}{0.791} & \textcolor{gray}{100.00} & \textcolor{gray}{4,150} & \textcolor{gray}{$1.0\times$} & \textcolor{gray}{16.20} \\
        \rule{0pt}{\dimexpr\ht\strutbox+2pt\relax}TeaCache (CVPR~25)~\cite{liu2025teacache} & 0.123 & 0.881 & 22.46 & \textbf{32.19} & 0.796 & 52.00 & 2,189 & $1.85\times$ & 8.74 \\
        MagCache (NeurIPS~25)~\cite{ma2025magcache} & 0.057 & 0.938 & 26.73 & 32.13 & 0.773 & \underline{44.00} & 2,218 & $1.86\times$ & 8.71 \\
        DiCache (ICLR~26)~\cite{bu2025dicache} & 0.038 & 0.954 & 28.98 & 32.16 & \underline{0.799} & 49.67 & 2,167 & $1.88\times$ & 8.61 \\
        SeaCache (CVPR~26)~\cite{chung2026seacache} & 0.021 & \underline{0.971} & \underline{31.92} & 32.11 & 0.779 & 50.05 & 2,106 & $1.90\times$ & 8.54 \\
        \hline
        \rowcolor{gray!8}
        \rule{0pt}{\dimexpr\ht\strutbox+2pt\relax}\textbf{AutoCache\textsubscript{Single} (Ours)} & \textbf{0.018} & \textbf{0.978} & \textbf{32.80} & \underline{32.17} & \textbf{0.816} & 50.00 & \underline{2,094} & $\underline{1.99}\times$ & \underline{8.14} \\

        \rowcolor{gray!8}
        \textbf{AutoCache\textsubscript{Best} (Ours)} & \textbf{0.018} & \textbf{0.978} & \textbf{32.80} & \underline{32.17} & \textbf{0.816} & \textbf{40.00} & \textbf{1,681} & $\mathbf{2.58}\times$ & \textbf{6.27} \\
        \bottomrule
    \end{tabular}
\vspace{-10pt}
\end{table*}

\begin{table}[!t]
    \centering
    \begingroup
    \setlength{\tabcolsep}{1pt}
    \caption{\textbf{AutoCache variants lead on reference fidelity in this video comparison.} \textsuperscript{$\dagger$} denotes results from the cited papers; unmarked baselines are our Wan2.1-T2V-1.3B reruns. Single, Best, and all ranking conventions follow Table~\ref{tab:quantitative-comparison}.}
    \vspace{-4pt}
    \label{tab:quantitative-comparison-b}
    \setlength{\aboverulesep}{0pt}
    \setlength{\belowrulesep}{0pt}
    \setlength{\cmidrulesep}{0pt}
    \resizebox{\columnwidth}{!}{%
    \begin{tabular}{@{}lrrr|r@{}}
            \toprule
            \textbf{Method} & \textbf{LPIPS\boldmath$\downarrow$} & \textbf{SSIM\boldmath$\uparrow$} & \textbf{PSNR\boldmath$\uparrow$} & \textbf{Speedup\boldmath$\uparrow$} \\
            \midrule
        \textcolor{gray}{Original (50 steps)} & \textcolor{gray}{0.000} & \textcolor{gray}{1.000} & \textcolor{gray}{$\infty$} & \textcolor{gray}{$1.0\times$} \\
        TeaCache {\scriptsize (CVPR~25)}~\cite{liu2025teacache} & 0.183 & 0.752 & 19.91 & $1.98\times$ \\
        DiCache {\scriptsize (ICLR~26)}~\cite{bu2025dicache} & 0.106 & 0.833 & 23.14 & $2.01\times$ \\
        MagCache-slow\textsuperscript{$\dagger$} {\scriptsize (NeurIPS~25)}~\cite{ma2025magcache} & 0.121 & 0.813 & 23.42 & $2.14\times$ \\
        NaviCache-mid\textsuperscript{$\dagger$} {\scriptsize (ICML~26)}~\cite{lv2026navicache} & 0.084 & 0.833 & 24.08 & $2.01\times$ \\
        ERTACache\textsuperscript{$\dagger$} {\scriptsize (ICLR~26)}~\cite{peng2026ertacache} & 0.110 & 0.820 & 23.77 & $2.17\times$ \\
        SeaCache {\scriptsize (CVPR~26)}~\cite{chung2026seacache} & 0.098 & 0.846 & 24.47 & $2.15\times$ \\
            \midrule
        \rowcolor{gray!8}\rule{0pt}{\dimexpr\ht\strutbox+2pt\relax}\textbf{AutoCache\textsubscript{Single} (Ours)} & \underline{0.065} & \underline{0.896} & \underline{27.29} & $\underline{2.34}\times$ \\
        \rowcolor{gray!8}\textbf{AutoCache\textsubscript{Best} (Ours)} & \textbf{0.050} & \textbf{0.917} & \textbf{28.74} & $\mathbf{2.45}\times$ \\
            \bottomrule
        \end{tabular}%
    }
    \par
    \endgroup
    \smallskip
    \captionsetup{hypcap=false}
    \caption{\textbf{AutoCache improves generation performance over other search-based baselines.} CLIPS.\ and ImageR.\ denote CLIPScore and ImageReward.}
    \label{tab:flux1-search-comparison}
    \footnotesize
    \setlength{\tabcolsep}{1.25pt}
    \setlength{\aboverulesep}{0pt}
    \setlength{\belowrulesep}{0pt}
    \resizebox{\linewidth}{!}{%
    \begin{tabular}{@{}lrrr|rr|r@{}}
        \toprule
        \textbf{Method} & \textbf{LPIPS $\downarrow$} & \textbf{SSIM $\uparrow$} & \textbf{PSNR $\uparrow$} & \textbf{CLIPS. $\uparrow$} & \textbf{ImageR. $\uparrow$} & \textbf{Speedup $\uparrow$} \\
        \hline
        \multicolumn{7}{@{}l}{\textit{28 steps, $1024\times1024$}} \\
        \hline
        BudCache~\cite{lei2026budcache} & 0.180 & 0.826 & \textbf{25.12} & \textbf{31.87} & 0.954 & $2.66\times$ \\
        AutoCache (Ours) & \textbf{0.171} & \textbf{0.834} & 24.99 & \textbf{31.87} & \textbf{0.988} & $\mathbf{2.70}\times$ \\
        \hline
        \multicolumn{7}{@{}l}{\textit{20 steps, $256\times256$}} \\
        \hline
        ECAD Fast~\cite{aggarwal2026ecad} & 0.463 & 0.446 & 13.21 & 31.34 & \textbf{0.759} & $2.25\times$ \\
        AutoCache (Ours) & \textbf{0.137} & \textbf{0.762} & \textbf{22.37} & \textbf{31.66} & 0.729 & $\mathbf{2.39}\times$ \\
        \bottomrule
    \end{tabular}%
    }
\vspace{-10pt}
\end{table}

%% file: 4_conclusion.tex
\section{Conclusion}

We introduce AutoCache, a training-free framework that uses an LLM agent to automatically design caching policies for vision generation. Experiments on Qwen-Image-2.1, FLUX3-Image-Klein-Base, and Wan2.1-T2V-1.3B demonstrate favorable fidelity--efficiency trade-offs across image and video generation. Ablations show how observations, evaluation feedback, and reference targets shape policy discovery, while transfer experiments demonstrate the reuse of frozen policies across benchmarks and backbones. These results establish generation feedback as a practical basis for automatically constructing effective caching policies.

%% file: llm_usage.tex
\section*{LLM Usage Statement}
We used OpenAI Codex to edit and refine author-produced text, experimental designs and analyses, figures and visual materials, data-related materials, and research ideas, claims, and conclusions. For related work and citations, and for code and implementation, we used tool-generated work through one-shot or interactive assistance; the authors reviewed, edited, or approved that work. We did not provide the full manuscript or major parts of it to an LLM provider to obtain reviewer-style feedback. The authors take full responsibility for all submitted content, regardless of any LLM or AI-tool use.

%% file: 5_supp.tex

\section{Vocabulary and Notation}
\label{app:vocabulary}

Table~\ref{tab:vocabulary} collects the terms used in the main paper and appendix, grouped by policy execution, offline search, and evaluation. Runtime observations inform a caching decision, whereas evaluation feedback informs the offline search. A full-computation reference is an output used to measure fidelity; reference targets are scores supplied to the search agent.

\input{tables/vocabulary}

\section{Implementation and Scoring Details}
\label{app:implementation-details}

This section expands the cache-execution rule in Equation~\ref{eq:cache-features} and the policy-selection procedure in Section~\ref{sec:policy-selection}. We first consolidate the experiment settings, then explain how a cache decision translates into backbone evaluations and state the conventions used to aggregate evaluation feedback. Appendix~\ref{app:vocabulary} provides a glossary for reference.

\subsection{Experiment Settings}
\label{app:experiment-settings}

\input{experiment-settings-details}

\subsection{Backbone-Specific Cache Execution}
\label{app:backbone-execution}

This section expands the residual-cache rule in Equation~\ref{eq:cache-features} and explains the NFE accounting used in Section~\ref{sec:implementation}. Table~\ref{tab:observation-api} gives the exact observation keys and definitions.

\paragraph{Qwen-Image-2.1.}
A refresh runs the backbone once and stores its residual. Reuse adds that residual to the current input features and costs zero full backbone evaluations.

\paragraph{Wan2.1.}
One cache decision controls both classifier-free guidance branches at each sampling step. The branches share the latent, embedded input, and timestep, but use separate text conditioning and residual caches. On a refresh, each branch stores its output-minus-input residual; on reuse, it adds that residual to its current input. A refresh costs two full backbone evaluations; reuse costs zero. After combining both predictions using classifier-free guidance, the solver updates the latent once.

\section{Search Behavior and Cost}
\label{app:offline-search}

\subsection{Agent Activities}
\label{app:agent-activities}

Table~\ref{tab:agent-activity-full} lists the search rounds in which the agent performed each activity. The last signal revision occurred in round 3 for Qwen and round 8 for both FLUX and Wan. The agent designed a probe in round 1 on all three backbones. It designed additional probes in rounds 5 and 8 on FLUX and rounds 5 and 7 on Wan.

\noindent
\begin{minipage}[t]{0.48\textwidth}
  \vspace{0pt}
  \input{tables/observation-api}
\end{minipage}\hfill
\begin{minipage}[t]{0.48\textwidth}
  \vspace{0pt}
  \input{tables/agent-activity-full}
\end{minipage}

\subsection{Offline Search Cost}
\label{app:cost-accounting}
\label{app:search-cost-ablation}
\label{app:agent-usage}

We count all agent calls in each nine-round search, including calls for diagnostics and replacement proposals. We count each session's cumulative token total once. Input tokens include cached tokens. We measure response time from request to completion and report either the sum over calls or the mean per call.

\paragraph{Qwen ablations.}
Table~\ref{tab:qwen-search-cost} reports the cost of the variants in Table~\ref{tab:qwen_search_ablation}(a). Removing the four preset latent and feature observations increased token use from 7.318M to 11.807M. Removing inter-round evaluation feedback reduced it to 3.903M.

\noindent\begin{minipage}{\textwidth}
  \centering
  \captionsetup{hypcap=false}
  \captionof{table}{\textbf{Agent usage across Qwen search ablations.} Bold marks the lowest cost in each column.}
  \label{tab:qwen-search-cost}
  \begin{tabular}{@{}l|rr@{}}
    \toprule
    \textbf{Variant} & \textbf{Total agent response time (min) \boldmath$\downarrow$}
      & \textbf{Tokens (M) \boldmath$\downarrow$} \\
    \midrule
    w/o latent/feature observations & 68.76 & 11.807 \\
    w/o evaluation feedback & \textbf{33.29} & \textbf{3.903} \\
    \rowcolor{gray!12}
    AutoCache (Ours) & 41.98 & 7.318 \\
    \bottomrule
  \end{tabular}
\end{minipage}

\paragraph{Agent comparison.}
On Qwen-Image-2.1, DeepSeek used more input and output tokens than Astra and took longer per call on average (Table~\ref{tab:wan-agent-usage}).

\noindent\begin{minipage}{\textwidth}
  \centering
  \captionsetup{hypcap=false}
  \captionof{table}{\textbf{Token use per search and mean response time per agent call.}}
  \label{tab:wan-agent-usage}
  \setlength{\tabcolsep}{2pt}
  \setlength{\aboverulesep}{0pt}
  \setlength{\belowrulesep}{0pt}
  \setlength{\cmidrulesep}{0pt}
  \begin{tabular*}{\textwidth}{@{\extracolsep{\fill}}ll|rr|r@{}}
    \toprule
    \textbf{Model} & \textbf{Agent} & \textbf{Input tokens} & \textbf{Output tokens}
      & \textbf{Mean time per call} \\
    \midrule
    \multirow{2}{*}{Wan2.1} & \texttt{GPT-Astra-high}  & 8,052,923 & 86,161 & 346.48\,s \\
      & \texttt{DeepSeek-V4-Pro} & 31,126,215 & 352,188 & 478.95\,s \\
    \hline
    \multirow{2}{*}{Qwen-Image-2.1}
      & \texttt{GPT-Astra-high}  & 7,240,726 & 76,879 & 251.86\,s \\
      & \texttt{DeepSeek-V4-Pro} & 29,232,774 & 312,357 & 334.85\,s \\
    \bottomrule
  \end{tabular*}
\end{minipage}

\section{Search Prompts}
\label{app:search-prompts}

Appendices~\ref{app:qwen-search-prompt} and~\ref{app:wan-search-prompt}
reproduce the full Qwen-Image-2.1 and Wan2.1 prompts, respectively.
To reconstruct the FLUX prompt, follow the editing instructions outside each box
and copy the text inside it verbatim. Keep all other Qwen instructions.

\input{prompts/agent-overview}

\begingroup
\definecolor{qwenpromptink}{HTML}{315E66}
\definecolor{qwenpromptline}{HTML}{CAD9DC}
\definecolor{qwenpromptpaper}{HTML}{F7F9FA}
\definecolor{qwenprompttitle}{HTML}{E7EFF0}
\newtcolorbox{qwenprompt}[1]{
  enhanced,breakable,
  colback=qwenpromptpaper,colframe=qwenpromptline,
  colbacktitle=qwenprompttitle,coltitle=qwenpromptink,
  title={#1},
  fonttitle=\sffamily\bfseries\small,
  fontupper=\normalfont\fontsize{9.5}{12}\selectfont,
  boxrule=0.45pt,arc=2pt,
  borderline west={1.5pt}{0pt}{qwenpromptink},
  left=10pt,right=10pt,top=7pt,bottom=7pt,
  toptitle=5pt,bottomtitle=5pt,
  before skip=10pt,after skip=10pt,
  pad at break*=5pt,
  before upper={\raggedright\setlength{\parindent}{0pt}\setlength{\parskip}{5pt}}
}

\lstset{
  basicstyle=\ttfamily\fontsize{8.5}{10.5}\selectfont,
  columns=fullflexible,keepspaces=true,
  breaklines=true,breakatwhitespace=false,
  showstringspaces=false,
  aboveskip=4pt,belowskip=4pt,
  xleftmargin=5pt,xrightmargin=5pt
}

\subsection{Qwen-Image-2.1}
\label{app:qwen-search-prompt}

\input{prompts/qwen_search}

\subsection{FLUX3-Image-Klein-Base}
\label{app:flux-search-prompt}

Replace the opening paragraph of Part~1 of the Qwen prompt with the text below.

\begin{nolinenumbers}
\begin{qwenprompt}{1. Objective and scoring}
Design reusable whole-backbone residual-cache strategies for FLUX3-Image-Klein-Base. The target scores are NFE: 50, PSNR: 31.9155, SSIM: 0.9700, LPIPS: 0.0208. Your goal is NFE at or below this target, strictly higher development-mean PSNR and SSIM, and strictly lower development-mean LPIPS. Final qualification requires all three quality conditions and development-mean NFE \textless{}= 50. Loss remains feedback and selects only the final balanced representative.\par
\end{qwenprompt}
\end{nolinenumbers}

Append the following paragraph to Part~5 of the Qwen prompt.

\begin{nolinenumbers}
\begin{qwenprompt}{5. Handoff, evaluation, and final selection}
FLUX3 uses 50 sampling nodes and CFG=4. A shared policy decision controls both CFG branches, with separate residual caches. NEW uses 2 NFE and REUSE uses 0; the all-NEW reference uses 100 NFE. Generation uses the original DrawBench prompt without prompt expansion. Numeric targets are supplied by the user for FLUX3.\par
\end{qwenprompt}
\end{nolinenumbers}

\subsection{Wan2.1}
\label{app:wan-search-prompt}

\input{prompts/wan21_search}

\endgroup

\input{appendix-policies}

%% file: tables/vocabulary.tex
\begingroup
\small
\renewcommand{\arraystretch}{1.12}
\setlength{\tabcolsep}{5pt}
\begin{longtable}{@{}>{\raggedright\arraybackslash}p{0.28\textwidth}>{\raggedright\arraybackslash}p{\dimexpr0.72\textwidth-10pt\relax}@{}}
\caption{\textbf{Policy execution, offline search, and evaluation use distinct terms.} Definitions and symbols follow the main text. Metric arrows indicate the preferred direction.}
\label{tab:vocabulary}\\
\toprule
\textbf{Term or symbol} & \textbf{Meaning in this paper} \\
\midrule
\endfirsthead
\multicolumn{2}{@{}l}{\textbf{Table~\thetable\ (continued)}}\\
\toprule
\textbf{Term or symbol} & \textbf{Meaning in this paper} \\
\midrule
\endhead
\midrule
\multicolumn{2}{r@{}}{Continued on the next page}\\
\endfoot
\bottomrule
\endlastfoot

\multicolumn{2}{@{}l}{\textbf{Policy execution during generation}}\\*
Caching policy, $\pi=(\mathbf g,d)$
& Executable signal extractor and decision function that together choose when to refresh or reuse the residual cache. ``Cache policy'' in diagrams denotes the same object. \\
Sampling step, $k$
& One update of the latent $\mathbf x_k$ by the original solver; Figure~\ref{fig:method} instead indexes steps by decreasing diffusion time $t$. Reuse skips backbone computation, not the solver's latent update. \\
Input features, $\mathbf F_k$
& The embedded latent $\mathbf E_{\boldsymbol\theta}(\mathbf x_k)$ before the backbone blocks and timestep modulation; denoted $h_t$ in Figure~\ref{fig:method}. \\
Backbone, $\mathbf B_{\boldsymbol\theta}$
& The expensive block stack whose full evaluations are counted by NFE. The diagram uses $F(h_t)$ for its output; $\mathbf F_k$ in the equations denotes its input features. \\
Cached residual, $\mathbf r_{q_k}$
& Backbone output minus input features at the most recent refresh step $q_k<k$; reuse adds it to the current input features. \\
Refresh, $\mathrm{NEW}$
& Run all backbone blocks and replace the cached residual. A refresh is mandatory when no residual is available. \\
Reuse, $\mathrm{REUSE}$
& Skip the backbone blocks and retain the stored residual. The output head and solver still run. \\
Base observations, $\mathbf o_k$
& Fixed scalar measurements of sampling progress, latent/input-feature changes, and cache history, listed in Table~\ref{tab:observations}. \\
Signal extractor, $\mathbf g$
& \texttt{extract\_signals} in \texttt{signals.py}; computes agent-designed scalar signals $\mathbf z_k$ from exposed tensors and history. Figure~\ref{fig:method} labels this component \texttt{signal.py}. \\
Decision function, $d$
& \texttt{choose} in \texttt{updater.py}; uses base observations, extracted signals, and scalar memory to return action $a_k\in\{\mathrm{NEW},\mathrm{REUSE}\}$. \\
Per-sample state, $S_k=(s_k,T_k)$
& Scalar memory $s_k$ and tensor history $T_k$, reset for each generated sample. The extractor can update both; the decision function updates scalar memory. \\
Cache age and availability
& Cache age is the noise-coordinate distance $\sigma_{q_k}-\sigma_k$, not elapsed time. The code field \texttt{has\_reference} indicates residual-cache availability, not the presence of a reference image or target scores. \\
Classifier-free guidance (CFG)
& Combines conditional and unconditional predictions. When both branches are evaluated separately, each full backbone evaluation counts toward NFE. \\

\midrule
\multicolumn{2}{@{}l}{\textbf{Offline policy search}}\\*
LLM search agent
& A fixed large language model that proposes and revises policy programs using evaluation feedback. It is not invoked during generation with the selected policy. \\
Training-free search
& Search changes policy code and constants, while backbone and LLM weights remain fixed. Candidate evaluation and diagnostics still incur offline computation. \\
Candidate and frozen policy
& A candidate is a proposed policy program. Its code is frozen for evaluation; a selected representative remains frozen for held-out evaluation and subsequent generation. \\
Search round and agent call
& A round allocates candidate slots and may contain several LLM calls, including diagnostic requests and permitted replacement attempts. Neither denotes a sampling step. \\
Development set, $\mathcal D_{\mathrm{dev}}$
& Fixed prompts and seeds used to evaluate candidates, provide search feedback, and select policies; called the exploration set in Figure~\ref{fig:method}. Held-out evaluation prompts are separate. \\
Held-out evaluation set
& Prompts reserved for evaluating frozen representatives after search; their scores are not used to revise policy code. \\
Evaluation feedback
& Measured quality, cost, execution outcomes, and diagnostic results returned to the agent during offline search. Final quality scores are not runtime policy inputs. \\
Diagnostic probe
& An agent-requested measurement or replay used to investigate a policy or trajectory under the diagnostic budget; it is not a deployed caching action. \\
Search archive, $\mathcal H$
& Records submitted policy programs, measurements, and execution status. Only completed evaluations enter Pareto comparisons. \\
Pareto frontier, $\mathcal F$
& Completed policies not dominated on the compared quality and cost metrics: no other policy is at least as good on every metric and strictly better on one. \\
Reference targets, $\mathcal T$
& Desired quality and cost scores supplied in the search prompt, either measured baseline scores or manually specified targets. They are not full-computation reference outputs. \\
Qualifying policies, $\mathcal Q$
& Completed new policies meeting all supplied quality and cost targets. If none qualify, selection uses completed new policies and records a fallback. \\

\midrule
\multicolumn{2}{@{}l}{\textbf{Evaluation and reporting}}\\*
Full-computation reference (all-NEW)
& Output generated with a refresh at every sampling step, using the same prompt, seed, and solver settings as the cached run. ``Original'' in qualitative figures denotes this reference. \\
Reference fidelity
& Similarity to the full-computation reference, measured by peak signal-to-noise ratio (PSNR, $\uparrow$), structural similarity (SSIM, $\uparrow$), and learned perceptual image patch similarity (LPIPS, $\downarrow$). It is distinct from prompt alignment. \\
CLIPScore and ImageReward ($\uparrow$)
& Image metrics for prompt alignment and predicted human preference, respectively. Table abbreviations \texttt{CLIPS.} and \texttt{ImageR.} denote these same metrics. \\
NFE ($\downarrow$)
& Number of full backbone evaluations per generated sample, counting separately evaluated guidance branches. Reuse contributes zero NFE; reported means may be fractional. \\
Generation latency and speedup
& Latency is measured generation time per sample. Speedup is full-computation latency divided by cached-run latency under matched settings; it is not an NFE ratio. \\
TFLOPs ($\downarrow$)
& Computational work per generated sample, in trillions of floating-point operations; this is not a throughput measurement in operations per second. \\
Aggregate ranking score, $J_i$, $\bar J$
& The heuristic quality--cost score in Section~\ref{sec:policy-selection}, averaged over development samples; lower is better. Its fidelity aggregate $Q_i$ is distinct from the qualifying-policy set $\mathcal Q$. It neither defines Pareto dominance nor updates model weights. \\
Offline search cost
& Search time and LLM token consumption, separate from generation latency. Agent response time measures request-to-completion time; token counts include diagnostic and replacement calls. \\
$\mathrm{AutoCache}_{\mathrm{Single}}\ \mathrm{(Ours)}$ and $\mathrm{AutoCache}_{\mathrm{Best}}\ \mathrm{(Ours)}$
& $\mathrm{AutoCache}_{\mathrm{Single}}\ \mathrm{(Ours)}$ reports all held-out metrics for the policy with the lowest mean development ranking score $\bar J$ per backbone. $\mathrm{AutoCache}_{\mathrm{Best}}\ \mathrm{(Ours)}$ reports the best held-out mean per metric across policies selected on the development set, so its columns may use different policies and need not describe a single executable policy. Both rows participate in the rankings in Tables~\ref{tab:quantitative-comparison-a} and~\ref{tab:quantitative-comparison-b}. Bold and underline mark the best and second-best distinct values within each backbone. Rankings use unrounded scores; ties in the underlying scores share a rank. \\
\end{longtable}
\endgroup

%% file: experiment-settings-details.tex
\label{app:autocache-reproduction}

\subsubsection{Backbones, Datasets, and References}

We search for image policies on Qwen-Image-2.1 and FLUX3-Image-Klein-Base using 30 DrawBench prompts for development and the remaining 170 for held-out evaluation. For video generation on Wan2.1-T2V-1.3B, we select 124 VBench development prompts in proportion to the 16 benchmark dimensions and use the remaining 820 for evaluation. Each prompt in these splits has a fixed seed. Each policy and baseline generates one sample per prompt using the same seed and generation settings as the full-computation reference.

\input{tables/experiment-settings}

\subsubsection{Generation Settings and Baselines}

Table~\ref{tab:autocache-generation-settings} lists the generation settings, including the official schedulers and their shifts. The main generation experiments on Qwen-Image-2.1, FLUX3-Image-Klein-Base, Wan2.1-T2V-1.3B, and FLUX.1-dev use NVIDIA H100 GPUs. Each worker generates one sample at a time and resets the policy state and cache for each sample. Workers on different GPUs process different prompts in parallel. We use BF16 for model execution and retain the FP32 operations in each official implementation. Wan1.3B uses \texttt{t5\_cpu=false} and \texttt{offload\_model=false}.

\input{tables/experiment-generation-settings}

Table~\ref{tab:autocache-baseline-settings} gives the operating points for the baselines we ran. Table~\ref{tab:wan-published-baseline-settings} gives the source configurations for the three Wan baselines whose scores we take from prior work.

\input{tables/experiment-baseline-settings}

\subsubsection{Evaluation Metrics and Cost}

\paragraph{Image and video quality.}
For images, we compute CLIPScore as $\max(100\cos(\mathbf e_{\rm image},\mathbf e_{\rm text}),0)$ using OpenAI CLIP ViT-B/32 and the original prompt. We use the saved ImageReward model and its preprocessing. PSNR and SSIM compare paired RGB images with \texttt{data\_range=255} and RGB as the SSIM channel axis. LPIPS uses AlexNet (version 0.1) with inputs scaled to $[-1,1]$. We average each metric over images. For videos, we compute PSNR, SSIM, and LPIPS on all 81 decoded frame pairs at the saved resolution. We process LPIPS in batches of four frames, including the final partial batch. We average frames within each video, then give each video equal weight.

\paragraph{Backbone evaluations.}
NFE counts full backbone calls. At guidance scale one, each Qwen refresh costs one call, giving 40 NFE for the full 40-step run. FLUX3 and Wan execute the two guidance branches separately, giving two calls per refresh and 100 NFE for a full 50-step run. A reuse step advances the scheduler at zero NFE. DiCache probe computation contributes to latency and TFLOPs.

\paragraph{Latency and speedup.}
We time generation from prompt processing through sampling and VAE decoding, including policy and cache operations, image postprocessing, and video model transfers when enabled. We synchronize CUDA at the timing boundaries. Model initialization, file encoding and saving, quality scoring, and offline search fall outside this interval. Speedup is the mean latency of full computation divided by the mean latency of the cached method under the same settings.

\paragraph{TFLOPs.}
We profile generation on three fixed samples and report mean TFLOPs per output, counting a multiply--add as two operations and $10^{12}$ operations as one TFLOP. The profiler counts registered matrix, convolution, attention, and elementwise operations in the executed path, including CFG branches and DiCache probes. The same rules cover text encoding, VAE decoding, and policy arithmetic within the profiled function. Attention counts include both query--key and attention--value products. We count Wan fused attention explicitly and use the query-head count for grouped-query attention. The profiler records unsupported operations separately. We measure latency in separate runs.

\subsubsection{Search Protocol and Agent Feedback}

The default agent, \texttt{gpt-6-astra} with high reasoning effort, starts with development measurements for the all-NEW reference. It writes \texttt{signals.py} to extract signals before prediction and \texttt{updater.py} to choose between full computation and residual reuse. We allocate ten candidate slots in round one and five in each of the next eight rounds, for 50 slots in addition to the reference. Image searches allow up to 12 agent calls and three replacement batches per round. Tables~\ref{tab:autocache-search-settings} and~\ref{tab:autocache-search-variants} report the candidate counts for each run.

After each round, the agent receives mean development scores, code for policies on the cumulative Pareto frontier, and any evaluation or interface errors. We compute the frontier over all fully evaluated candidates. For both tasks, it favors higher PSNR and SSIM and lower LPIPS, NFE, and latency. Image searches also favor higher CLIPScore and ImageReward. A policy dominates another if it matches or improves on every objective and improves on at least one.

The agent can inspect saved policy code, per-sample scores, and trajectories with stepwise observations and actions. It can also request a probe on the original pre-prediction tensors. Each search has a separate budget of nine probe reruns.

\subsubsection{Qualification and Final Policy Selection}
\label{app:autocache-selection}
\label{app:ranking-score}

\paragraph{Ranking objective.}
For sample $i$, we combine fidelity and NFE in the video score and include prompt alignment and preference in the image score:
\begin{align}
Q_i &= \mathrm{PSNR}_i+100\bigl(\mathrm{SSIM}_i+1-\mathrm{LPIPS}_i\bigr),\\
J_i^{\mathrm{vid}} &= \frac{\sqrt{\mathrm{NFE}_i}}{Q_i},\\
J_i^{\mathrm{img}} &= \frac{\sqrt{\mathrm{NFE}_i}}
 {Q_i+\mathrm{CLIPScore}_i+100\,\mathrm{ImageReward}_i},\\
\bar J(\pi) &= \frac{1}{|\mathcal{I}_\pi|}\sum_{i\in\mathcal{I}_\pi}J_i(\pi).
\label{eq:autocache-ranking-objective}
\end{align}
On either split, $\mathcal I_\pi$ contains the samples with a valid $J_i$. A nonpositive denominator gives a \texttt{null} score. These samples contribute to all other metrics. An empty $\mathcal I_\pi$ gives a \texttt{null} mean. We assign the initial all-NEW reference a score of one. For other samples, positive infinite PSNR gives $J_i=0$.

\paragraph{Candidate pool.}
A policy qualifies when its development means meet all applicable targets in Table~\ref{tab:autocache-targets}. Quality targets use strict inequalities and the NFE upper bound is inclusive. We select representatives from the qualifying policies. If none qualify, or in the no-fixed-target variant, we use all candidates that completed evaluation.

\input{tables/experiment-qualification-targets}

\paragraph{Representatives and held-out reporting.}
Within this pool, image searches select one policy for each of five development criteria: highest CLIPScore, highest ImageReward, lowest LPIPS, lowest NFE, and lowest $\bar J$. Video searches use lowest LPIPS, lowest latency, and lowest $\bar J$. We break ties by NFE, latency, and policy identifier. Categories can select the same policy. We freeze and evaluate each distinct representative once on the held-out set. The $\mathrm{AutoCache}_{\mathrm{Single}}$ row reports all metrics for the policy with the lowest development $\bar J$. The $\mathrm{AutoCache}_{\mathrm{Best}}$ row reports the best held-out mean for each metric across the selected representatives.

\subsubsection{Ablations and Frozen Transfer}

\paragraph{Observations, feedback, and custom signals.}
The observation ablation removes four preset scalars: absolute and relative changes in the latent and in the backbone input feature. The agent retains access to the raw tensors through \texttt{extract\_signals}. In the feedback ablation, the agent receives proposal code, explanations, conversation history, and code or interface errors during search. After it submits all proposals, we run generation, scoring, and requested diagnostics, then apply the standard representative-selection procedure.
We fix \texttt{signals.py} to its initial implementation, which returns an empty dictionary. We run the same nine-round Qwen-Image-2.1 search on 30 DrawBench development prompts. The full method improves PSNR, SSIM, LPIPS, and CLIPScore. The fixed-signal variant achieves lower NFE and higher ImageReward.

\paragraph{Reference targets and search agent.}
The Qwen target ablations use TeaCache targets, SeaCache targets, synthetic targets, or no fixed targets (Table~\ref{tab:autocache-targets}). The alternative-agent runs use \texttt{deepseek-v4-pro} with the same task settings, budget, and selection rule. Appendix~\ref{app:agent-usage} reports reasoning settings, token use, and response time.

\paragraph{Frozen transfer to GenEval~2.}
We apply the frozen Qwen policy from the $\mathrm{AutoCache}_{\mathrm{Single}}$ row of Table~\ref{tab:quantitative-comparison-a} to 800 GenEval~2 prompts. We generate one $1024\times1024$ image per prompt with seed 42, 40 sampling steps, and guidance scale one. We measure fidelity against the paired full-computation outputs. Transfer baselines use SeaCache at threshold 0.30 and DiCache at threshold 0.40 with warmup ratio 0.20 and probe depth one.

\paragraph{Model transfer to FLUX.1-dev.}
We apply the policy discovered on FLUX3-Image-Klein-Base (5.6B, $1024\times1024$) to FLUX.1-dev (12B, $256\times256$) with both policy files frozen. We evaluate it on the same 170 held-out DrawBench prompts, using 50 sampling steps and guidance scale 5. 

\subsubsection{FLUX.1-dev Search-Based Comparisons}
\label{app:flux1-budcache}
BudCache~\cite{lei2026budcache} uses simulated annealing and hill climbing to select refresh steps under a fixed NFE budget.
ECAD~\cite{aggarwal2026ecad} uses evolutionary search to select a caching schedule for each layer.
We select policies on 30 DrawBench development prompts and report means on the remaining 170 prompts, using fixed prompt--seed pairs.

\paragraph{28-step search and comparison with BudCache.}
We use the official BudCache implementation and its released 10-NFE schedule. We generate $1024\times1024$ images with guidance scale 3.5, BF16 backbone and text encoders, and an FP32 VAE. AutoCache uses \texttt{GPT-6-Astra} with high reasoning effort to evaluate 50 candidate policies over nine rounds.

\paragraph{20-step search and comparison with ECAD Fast.}
We run a separate policy search at 20 steps with $256\times256$ images and guidance scale 5. We compare the frozen policy with the released ECAD Fast schedule, using the same full-computation reference to calculate both speedups.

%% file: tables/experiment-settings.tex
\begin{table*}[!htbp]
\centering\fontsize{7.5}{8.7}\selectfont
\setlength{\tabcolsep}{2pt}
\caption{Search and frozen-transfer settings. Development data determine policies; held-out data determine final quality scores.}
\label{tab:autocache-search-settings}
\label{tab:experiment-settings}
\begin{tabular}{@{}>{\raggedright\arraybackslash}p{\dimexpr.15\textwidth-2\tabcolsep\relax}>{\raggedright\arraybackslash}p{\dimexpr.12\textwidth-2\tabcolsep\relax}>{\raggedright\arraybackslash}p{\dimexpr.11\textwidth-2\tabcolsep\relax}>{\raggedright\arraybackslash}p{\dimexpr.11\textwidth-2\tabcolsep\relax}>{\raggedright\arraybackslash}p{\dimexpr.075\textwidth-2\tabcolsep\relax}>{\raggedright\arraybackslash}p{\dimexpr.135\textwidth-2\tabcolsep\relax}>{\raggedright\arraybackslash}p{\dimexpr.30\textwidth-2\tabcolsep\relax}@{}}
\toprule
\textbf{Task / backbone} & \textbf{Benchmark / subset} & \textbf{Search agent} & \textbf{Search mode} & \textbf{Dev. / eval.} & \textbf{Budget / actual valid candidates} & \textbf{Objectives / final selection} \\
\midrule
Image search: Qwen-Image-2.1 & DrawBench; original prompts & \texttt{gpt-6-astra}; high & Edit both programs & 30 / 170 images & 9 rounds; $10+8\times5$ slots; 50 complete, unique & Five image quality metrics; NFE and latency feedback. Image representatives; single policy minimizes $\bar J_{\rm img}$. \\
\addlinespace[1pt]
Image search: FLUX3-Image-Klein-Base & DrawBench; original prompts & \texttt{gpt-6-astra}; high & Edit both programs & 30 / 170 images & 9 rounds; $10+8\times5$ slots; 50 complete, unique & Image quality and cost feedback; qualification uses PSNR, SSIM, LPIPS and NFE. Image representatives; single policy minimizes $\bar J_{\rm img}$. \\
\addlinespace[1pt]
Video search: Wan2.1-T2V-1.3B & VBench; proportional selection over 16 dimensions & \texttt{gpt-6-astra}; high & Edit both programs & 124 / 820 videos & 9 rounds; $10+8\times5$ slots; 50 complete, unique & PSNR, SSIM, LPIPS, NFE and latency feedback. Video representatives; single policy minimizes $\bar J_{\rm vid}$. \\
\midrule
Frozen transfer: Qwen-Image-2.1 & GenEval 2; 800 prompts & Frozen policy & Frozen programs & 0 new / 800 images & Source search & Apply the selected DrawBench policy unchanged. \\
\addlinespace[1pt]
Model transfer: FLUX3 to FLUX.1-dev & DrawBench; original prompts & Frozen policy & Frozen programs & 0 new / 170 images & Source search & Apply the frozen FLUX3 policy to FLUX.1-dev at $256\times256$ with 50 steps and guidance scale 5. \\
\bottomrule
\end{tabular}
\par\smallskip
\begin{minipage}{\textwidth}\footnotesize
Both programs are \texttt{signals.py} and \texttt{updater.py}. Candidate counts and final selection include agent-proposed policies. Complete candidates finish development-set evaluation; unique counts refer to executable program structure. $\bar J$ is the mean per-sample objective defined in Appendix~\ref{app:autocache-selection}. Selection uses the qualifying candidate pool when qualification is enabled and candidates qualify; otherwise it uses all successfully evaluated agent-proposed candidates. Search-agent response time and tokens are offline costs, excluded from generation latency.
\end{minipage}
\par\medskip
\caption{Search ablations and alternative agents. Image variants use the same DrawBench 30/170 split and generation configuration; the Wan alternative-agent comparison uses VBench 124/820.}
\label{tab:autocache-search-variants}
\begin{tabular}{@{}>{\raggedright\arraybackslash}p{\dimexpr.15\textwidth-2\tabcolsep\relax}>{\raggedright\arraybackslash}p{\dimexpr.12\textwidth-2\tabcolsep\relax}>{\raggedright\arraybackslash}p{\dimexpr.11\textwidth-2\tabcolsep\relax}>{\raggedright\arraybackslash}p{\dimexpr.11\textwidth-2\tabcolsep\relax}>{\raggedright\arraybackslash}p{\dimexpr.075\textwidth-2\tabcolsep\relax}>{\raggedright\arraybackslash}p{\dimexpr.135\textwidth-2\tabcolsep\relax}>{\raggedright\arraybackslash}p{\dimexpr.30\textwidth-2\tabcolsep\relax}@{}}
\toprule
\textbf{Variant / backbone} & \textbf{Benchmark / subset} & \textbf{Search agent} & \textbf{Search mode} & \textbf{Dev. / eval.} & \textbf{Budget / actual valid candidates} & \textbf{Objectives / final selection} \\
\midrule
Without four preset observations: Qwen & DrawBench; original prompts & \texttt{gpt-6-astra}; high & Edit both; raw tensors retained & 30 / 170 images & 9 rounds; 50 slots; 50 complete, unique & Remove only the four preset latent/feature scalars. Keep signal extraction and the original objective and qualification rules. \\
\addlinespace[1pt]
Without inter-round measured feedback: Qwen & Same split & \texttt{gpt-6-astra}; high & All proposals precede evaluation & 30 / 170 images & 9 rounds; 50 proposals; 46 complete, unique; 4 failed & Retain code/interface feedback and proposal history; defer measurements, diagnostics and Pareto feedback until proposals finish. \\
\addlinespace[1pt]
TeaCache targets: Qwen & Same split & \texttt{gpt-6-astra}; high & Edit both programs & 30 / 170 images & 9 rounds; 50 slots; 50 complete, unique & Substitute TeaCache reference targets and corresponding qualification conditions. \\
\addlinespace[1pt]
SeaCache targets: Qwen & DrawBench; original prompts & \texttt{gpt-6-astra}; high & Edit both programs & 30 / 170 images & 9 rounds; $10+8\times5$ slots; 50 complete, unique & Five image quality metrics; NFE and latency feedback. Image representatives; single policy minimizes $\bar J_{\rm img}$. \\
\addlinespace[1pt]
No fixed targets: Qwen & Same split & \texttt{gpt-6-astra}; high & Edit both programs & 30 / 170 images & 9 rounds; 50 slots; 53 attempts; 50 complete, unique & Remove fixed target scores and qualification; retain measured initial feedback and select from all completed candidates. \\
\addlinespace[1pt]
Synthetic strong targets: Qwen & Same split & \texttt{gpt-6-astra}; high & Edit both programs & 30 / 170 images & 9 rounds; 50 slots; 50 complete, unique & Use synthetic reference scores; retain nonqualifying policies in feedback and use the standard fallback if none qualify. \\
\midrule
Alternative agent: Qwen & DrawBench; original prompts & \texttt{deepseek-\allowbreak v4-pro} & Edit both programs & 30 / 170 images & 9 rounds; 50 slots; 50 complete, unique & Same task objective and qualification rules; single policy minimizes development $\bar J_{\rm img}$. \\
\addlinespace[1pt]
Alternative agent: Wan1.3B & VBench; same split & \texttt{deepseek-\allowbreak v4-pro} & Edit both programs & 124 / 820 videos & 9 rounds; 50 candidates with complete evaluation & Same task objective and qualification rules; single policy minimizes development $\bar J_{\rm vid}$. \\
\bottomrule
\end{tabular}
\par\smallskip
\begin{minipage}{\textwidth}\footnotesize
Counts distinguish submitted attempts and successful evaluations. All variants retain the same mean-objective selection rule and held-out protocol unless explicitly varied above. Agent reasoning settings and usage accounting are reported in Appendix~\ref{app:agent-usage}.
\end{minipage}
\end{table*}
\FloatBarrier

%% file: tables/experiment-generation-settings.tex
\begin{table}[htbp]
\centering\small
\setlength{\tabcolsep}{4pt}\renewcommand{\arraystretch}{1.12}
\caption{Generation settings. Official scheduler configurations and inference precision are retained; sampling steps and full-computation NFE are reported separately.}
\label{tab:autocache-generation-settings}
\begin{tabular}{@{}*{5}{>{\raggedright\arraybackslash}p{\dimexpr.20\textwidth-2\tabcolsep\relax}}@{}}
\toprule
\textbf{Setting} & \textbf{Qwen-Image-2.1} & \textbf{FLUX3-Image-Klein-Base} & \textbf{Wan2.1-T2V-1.3B} & \textbf{FLUX.1-dev}\newline (for model transfer) \\
\midrule
Development / evaluation & 30 / 170 images & 30 / 170 images & 124 / 820 videos & 0 / 170 images \\
Scheduler & Official flow-matching Euler & Official flow-matching Euler & UniPC & Official flow-matching Euler \\
Sampling steps & 40 & 50 & 50 & 50 \\
Guidance scale & 1 & 4 & 6 & 5 \\
Timestep shift & Official configuration & Official configuration & 8 & Official configuration \\
Resolution ($W\times H$) & $1024\times1024$ & $1024\times1024$ & $832\times480$ & $256\times256$ \\
Frames / FPS & Single image & Single image & 81 / 16 & Single image \\
Nominal duration & --- & --- & $81/16\simeq5.06$ s & --- \\
Full-computation NFE & 40 & 100 & 100 & 50 \\
Samples per prompt--seed per method & 1 & 1 & 1 & 1 \\
Batch size per GPU & 1 & 1 & 1 & 1 \\
Hardware & NVIDIA H100 & NVIDIA H100 & NVIDIA H100 & NVIDIA H100 \\
Prompt processing & Original prompts & Original prompts & Original prompts & Original prompts \\
\bottomrule
\end{tabular}
\end{table}

%% file: tables/experiment-baseline-settings.tex
\begin{table}[htbp]
\centering\small
\setlength{\tabcolsep}{3pt}\renewcommand{\arraystretch}{1.12}
\caption{Baseline settings for our runs. TeaCache and SeaCache entries give reuse thresholds.}
\label{tab:autocache-baseline-settings}
\begin{tabular*}{\textwidth}{@{\extracolsep{\fill}}
>{\raggedright\arraybackslash}p{0.21\textwidth}l
>{\raggedright\arraybackslash}p{0.18\textwidth}l
>{\raggedright\arraybackslash}p{0.15\textwidth}l
>{\raggedright\arraybackslash}p{0.115\textwidth}@{}}
\toprule
\textbf{Backbone} & \textbf{TeaCache} & \textbf{DiCache} & \textbf{SeaCache} & \textbf{MagCache} & \textbf{DPCache} & \textbf{ECAD Fast} \\
\midrule
Qwen-Image-2.1\newline (40 steps) & 0.08 &
  $\delta=0.40$\newline Warmup ratio: 0.20\newline Warmup nodes: 9\newline Probe depth: 1 block & 0.30 &
  $\delta=0.06$\newline $K=5$\newline Retention: 0.10 & --- & --- \\
\addlinespace
FLUX3-Image-Klein-Base\newline (50 steps) & 0.30 &
  $\delta=0.10$\newline Warmup ratio: 0.20\newline Warmup nodes: 11\newline Probe depth: 1 block & 0.30 &
  $\delta=0.06$\newline $K=3$\newline Retention: 0.20 & --- & --- \\
\addlinespace
Wan2.1-T2V-1.3B\newline (50 steps) & 0.08 &
  $\delta=0.10$\newline Warmup ratio: 0.20\newline Warmup nodes: 10\newline Probe depth: 1 block & 0.27 &
  --- & --- & --- \\
\addlinespace
FLUX.1-dev\newline (50 steps except ECAD) & 0.30 &
  $\delta=0.10$\newline Warmup ratio: 0.20\newline Warmup nodes: 11\newline Probe depth: 1 block & 0.30 &
  --- & $K=25$ & 20 steps\newline (released) \\
\bottomrule
\end{tabular*}
\par\smallskip\begin{minipage}{\textwidth}\footnotesize
DiCache warmup-node counts exclude any separately forced final refresh. We select backbone-specific operating points on development prompts for comparable speedups and fix them before held-out evaluation.
\end{minipage}
\end{table}

\begin{table}[htbp]
\centering\small
\setlength{\tabcolsep}{4pt}\renewcommand{\arraystretch}{1.12}
\caption{Configurations from the source papers for the Wan2.1-T2V-1.3B results marked with \textsuperscript{$\dagger$} in Table~\ref{tab:quantitative-comparison-b}. All three use 50 sampling steps and 81 frames at 480p.}
\label{tab:wan-published-baseline-settings}
\begin{tabular}{@{}lp{0.58\textwidth}l@{}}
\toprule
\textbf{Method} & \textbf{Configuration} & \textbf{Source location} \\
\midrule
MagCache-slow~\cite{ma2025magcache} & $\delta=0.12$, $K=2$. The first 20\% (10 steps) use full computation. One prompt calibrates the magnitude ratios. & Sec.~4.1, Table~1 \\
NaviCache-mid~\cite{lv2026navicache} & $\tau=0.05I$, 10 initial alignment steps, and filter noise covariances $Q=R=0.05I$, where $I$ is the identity matrix. & Sec.~4.1, Table~1 \\
ERTACache~\cite{peng2026ertacache} & $\lambda=0.08$ for offline cache-policy calibration, with timestep adjustment and error rectification enabled. & Table~1 \\
\bottomrule
\end{tabular}
\end{table}

%% file: tables/experiment-qualification-targets.tex
\begin{table}[htbp]
\centering\small
\setlength{\tabcolsep}{4pt}\renewcommand{\arraystretch}{1.12}
\caption{Development-set qualification targets. All applicable inequalities must hold simultaneously; dashes indicate no qualification condition. These filters are separate from the ranking objective and from held-out reporting.}
\label{tab:autocache-targets}
\begin{tabular}{@{}lcccccc@{}}
\toprule
\textbf{Search setting} & \textbf{CLIPScore} & \textbf{ImageReward} & \textbf{PSNR} & \textbf{SSIM} & \textbf{LPIPS} & \textbf{NFE} \\
\midrule
Qwen default & $>30.7619$ & $>0.5325$ & $>29.9745$ & $>0.9186$ & $<0.0918$ & $\leq12.70$ \\
Qwen TeaCache targets & $>30.4336$ & $>0.1766$ & $>18.6710$ & $>0.7745$ & $<0.3010$ & $\leq13.70$ \\
Qwen SeaCache targets & $>30.8941$ & $>0.5284$ & $>28.8575$ & $>0.9274$ & $<0.0765$ & $\leq13.06$ \\
Qwen synthetic targets & $>32.0000$ & $>0.7000$ & $>32.0000$ & $>0.9500$ & $<0.0500$ & $\leq12$ \\
Qwen no fixed targets & --- & --- & --- & --- & --- & --- \\
FLUX default & -- & -- & $>31.9155$ & $>0.9700$ & $<0.0208$ & $\leq50$ \\
Wan default & --- & --- & $>25.1022$ & $>0.8520$ & $<0.0904$ & $\leq44$ \\
FLUX.1-dev, 28 steps (BudCache) & $>31.3839$ & $>0.8062$ & $>25.6649$ & $>0.8425$ & $<0.1739$ & $\leq10$ \\
FLUX.1-dev, 20 steps (ECAD Fast) & --- & --- & --- & --- & --- & --- \\
\bottomrule
\end{tabular}
\end{table}

%% file: tables/observation-api.tex
\centering
\small
\renewcommand{\arraystretch}{1.2}
\setlength{\tabcolsep}{3pt}
\begin{tabular*}{\linewidth}{@{\extracolsep{\fill}}
    >{\raggedright\arraybackslash}p{0.40\linewidth}
    >{\raggedright\arraybackslash}p{0.54\linewidth}@{}}
\toprule
\textbf{Observation} & \textbf{Definition} \\
\midrule
\multicolumn{2}{l}{\textbf{Sampling progress}} \\
sigma
& $\sigma_k$ \\
step\_\allowbreak delta\_\allowbreak sigma
& $\sigma_k-\sigma_{k+1}$ \\
\hline
\multicolumn{2}{l}{\textbf{Local latent/feature changes}} \\
latent\_\allowbreak abs\_\allowbreak change
& $\operatorname{mean}\!\left(|\mathbf{x}_k-\mathbf{x}_{k-1}|\right)$ \\
latent\_\allowbreak rel\_\allowbreak change
& $\displaystyle
   \frac{\operatorname{mean}\!\left(|\mathbf{x}_k-\mathbf{x}_{k-1}|\right)}
        {\operatorname{mean}\!\left(|\mathbf{x}_{k-1}|\right)}$ \\

feature\_\allowbreak abs\_\allowbreak change
& $\operatorname{mean}\!\left(|\mathbf{F}_k-\mathbf{F}_{k-1}|\right)$ \\
feature\_\allowbreak rel\_\allowbreak change
& $\displaystyle
   \frac{\operatorname{mean}\!\left(|\mathbf{F}_k-\mathbf{F}_{k-1}|\right)}
        {\operatorname{mean}\!\left(|\mathbf{F}_{k-1}|\right)}$ \\
\hline
\multicolumn{2}{l}{\textbf{Cache history}} \\
since\_\allowbreak real\_\allowbreak delta\_\allowbreak sigma
& $\sigma_{q_k}-\sigma_k$ \\
consecutive\_\allowbreak skips & Number of consecutive reuse steps\\
has\_\allowbreak reference
& $\mathbf{r}_{q_k}$ is available (Boolean) \\
\bottomrule
\end{tabular*}

\captionsetup{hypcap=false,position=bottom}
\captionof{table}{\textbf{The policy observes sampling progress, local changes, and reuse history.} Means cover all tensor elements. Change measurements are unavailable without a previous input; relative changes are unavailable when the denominator is at most $10^{-8}$.}
\label{tab:observation-api}

%% file: tables/agent-activity-full.tex
\centering
\small
\setlength{\tabcolsep}{3pt}
\begin{tabular*}{\linewidth}{@{\extracolsep{\fill}}l>{\raggedright\arraybackslash}p{0.40\linewidth}@{}}
  \toprule
  \textbf{Agent activity} & \textbf{Rounds} \\
  \midrule
  \multicolumn{2}{@{}l}{\textbf{Qwen-Image-2.1}} \\
  Inspect trajectories/observations & 2, 3, 4, 5, 6 \\
  Read per-sample metrics & 2, 3, 4, 5, 6, 7, 8, 9 \\
  Design a new probe & 1 \\
  Add or refine signals & 1, 2, 3 \\
  \midrule
  \multicolumn{2}{@{}l}{\textbf{FLUX3-Image-Klein-Base}} \\
  Inspect trajectories/observations & 1, 2, 3, 4, 5, 6, 7, 8, 9 \\
  Read per-sample metrics & 1, 3, 4, 5, 6, 7, 8, 9 \\
  Design a new probe & 1, 5, 8 \\
  Add or refine signals & 1, 2, 4, 5, 8 \\
  \midrule
  \multicolumn{2}{@{}l}{\textbf{Wan2.1-T2V-1.3B}} \\
  Inspect trajectories/observations & 1, 2, 3, 4, 5, 6, 7, 8, 9 \\
  Read per-sample metrics & 1, 2, 3, 4, 5, 6, 7, 8, 9 \\
  Design a new probe & 1, 5, 7 \\
  Add or refine signals & 3, 5, 8 \\
  \bottomrule
\end{tabular*}

\captionsetup{hypcap=false,position=bottom}
\captionof{table}{\textbf{Signal revisions end early for Qwen but continue into later rounds for FLUX and Wan.} Entries list every search round in which each activity was performed.}
\label{tab:agent-activity-full}

%% file: prompts/agent-overview.tex
\begin{center}
\begingroup
\setlength{\fboxsep}{7pt}
\setlength{\fboxrule}{0.4pt}
\fcolorbox{cvprblue!30}{cvprblue!5}{\begin{minipage}{\dimexpr\columnwidth-2\fboxsep-2\fboxrule\relax}
\small
\raggedright
\setlength{\parindent}{0pt}
\setlength{\parskip}{4pt}
\setlength{\abovedisplayskip}{5pt}
\setlength{\belowdisplayskip}{5pt}
\setlength{\abovedisplayshortskip}{3pt}
\setlength{\belowdisplayshortskip}{5pt}
\textcolor{cvprblue!75!black}{\textbf{Agent prompt}}\par
{\color{cvprblue!30}\hrule height 0.4pt}
\textcolor{cvprblue!75!black}{\textbf{Task.}} Reduce NFE while meeting quality targets. Also check measured latency.\par
\textcolor{cvprblue!75!black}{\textbf{Editable code.}} Revise \texttt{extract\_signals} and \texttt{choose} within the supplied interface.\par
\textcolor{cvprblue!75!black}{\textbf{Evidence.}} Use policy code and development metrics. Inspect trajectories or request bounded diagnostics.\par
\textcolor{cvprblue!75!black}{\textbf{Scoring.}} For each development sample $i$, compute the fidelity aggregate
\[
Q_i=\mathrm{PSNR}_i+100\bigl(\mathrm{SSIM}_i+1-\mathrm{LPIPS}_i\bigr).
\]
Then compute the score for the task:
\[
\begin{aligned}
J_i^{\mathrm{vid}}&=\frac{\sqrt{\mathrm{NFE}_i}}{Q_i},\\[4pt]
J_i^{\mathrm{img}}&=\frac{\sqrt{\mathrm{NFE}_i}}
 {Q_i+\mathrm{CLIPScore}_i+100\,\mathrm{ImageReward}_i}.
\end{aligned}
\]
Average over development samples with valid scores ($i\in\mathcal{I}_\pi$):
\[
\bar J(\pi)=\frac{1}{|\mathcal{I}_\pi|}\sum_{i\in\mathcal{I}_\pi}J_i(\pi).
\]
Lower is better. Check individual metrics and whether the targets are met as well.\par
\textcolor{cvprblue!75!black}{\textbf{Return.}} Submit candidate programs with a change description, evidence, and hypothesis, or request a diagnostic.
\end{minipage}}
\endgroup
\end{center}

%% file: prompts/qwen_search.tex
\begingroup
\begin{nolinenumbers}
\begin{qwenprompt}{1. Objective and scoring}
Design reusable whole-backbone residual-cache strategies for Qwen-Image-2.1. The current best baseline scores are NFE: 12.70, CLIPScore: 30.7619, ImageReward: 0.5325, PSNR: 29.9745, SSIM: 0.9186, LPIPS: 0.0918. Your goal is NFE approximately equal to or lower than this baseline, strictly higher development-mean CLIPScore, ImageReward, PSNR and SSIM, and strictly lower development-mean LPIPS. Final qualification requires all five quality conditions and development-mean NFE \textless{}= 12.7. Loss remains feedback and selects only the final balanced representative.\par
For each image:\par
\begin{lstlisting}
loss = sqrt(NFE) / (CLIPScore + 100*ImageReward + PSNR
              + 100*SSIM + 100 - 100*LPIPS)
\end{lstlisting}
Strategy loss is the mean of per-image losses over the fixed development set. There is no PSNR cap or loss normalization. Only the initial all-NEW control has an assigned loss of 1. JSON psnr=null means positive infinity, giving per-image formula loss=0. If the denominator is nonpositive, set that image's loss to \texttt{null}. Exclude the image from the mean loss and include it in all other metric averages.\par
Higher CLIPScore (prompt alignment), ImageReward (human preference), PSNR (pixel fidelity), and SSIM (structural fidelity) are better. Lower LPIPS (perceptual distance), NFE (full backbone calls), generation time, and loss are better. PSNR/SSIM/LPIPS compare with fixed matching all-NEW reference images. ImageReward can be negative.\par
Generation time is measured separately; it is not a term in the loss formula.\par
\end{qwenprompt}

\begin{qwenprompt}{2. Information available}
Read \texttt{round\_\allowbreak input.json} in the current workspace.\par
The first round provides the initial all-NEW strategy and its measured results. Subsequent rounds provide every strategy on the current Pareto frontier, including its ID, complete code, mean loss, five mean quality scores, mean NFE, and mean generation time. Every qualifying new strategy outside the frontier is also supplied under \texttt{qualified\_\allowbreak outside\_\allowbreak pareto}. These two lists form the default union without repeating strategy code or scores.\par
The Pareto frontier contains strategies that no other evaluated strategy dominates: dominance requires being no worse on all five quality metrics, NFE, and generation time, and strictly better on at least one. This preserves multiple useful starting points rather than only the lowest-loss strategy. Both qualifying and nonqualifying frontier strategies are supplied with quality status.\par
Each request also provides the current round, requested number of new strategies, remaining budget, and new feedback: execution/submission errors and newly completed diagnostics.\par
Available on demand at the supplied paths:\par
\begin{itemize}
\setlength{\itemsep}{2pt}\setlength{\parskip}{0pt}\setlength{\parsep}{0pt}
\item Historical strategy code and mean scores, in the same entry format as pareto.
\item Per-image quality scores, NFE, time, and loss.
\item Per-node observations, added signals, actions, conditions, and operands.
\end{itemize}
\texttt{round\_\allowbreak input.json} lists direct per-strategy and per-image paths under \texttt{on\_\allowbreak demand.strategy\_\allowbreak materials}. Read \texttt{trajectory\_\allowbreak and\_\allowbreak observations} directly. \texttt{history\_\allowbreak strategies} contains completed strategies outside the default pool. Imported all-NEW references have actions only when \texttt{observations\_\allowbreak available} is false.\par
Read-only project code is available for inspecting the sampling and cache implementation.\par
\end{qwenprompt}

\begin{qwenprompt}{3. Mechanism and editable interface}
NEW evaluates the backbone and caches:\par
\begin{lstlisting}
residual = output_feature - input_feature
\end{lstlisting}
REUSE adds the cached residual to the current input feature and executes the output head. Both actions execute the original scheduler update. Signal extraction and choose run once per image at each sampling node, before the current full backbone prediction. Each image has independent state and cache.\par
Each strategy contains two editable function bodies:\par
\begin{itemize}
\setlength{\itemsep}{2pt}\setlength{\parskip}{0pt}\setlength{\parsep}{0pt}
\item \texttt{signals.py}: \texttt{extract\_\allowbreak signals}(tensors, state) Returns a dictionary of finite Python scalars, booleans, or null.
\item \texttt{updater.py}: choose(observation, signals, state) Returns \texttt{SkipAction(False)} for NEW or \texttt{SkipAction(True)} for REUSE.
\end{itemize}
The first request's interface object defines the nine base observations, their formulas, tensor positions, and supported operations. Use the base observations, derive new signals from exposed tensors, or combine both.\par
Tensor inputs are latent, feature, \texttt{previous\_\allowbreak latent}, and \texttt{previous\_\allowbreak feature}. They are isolated per-image copies. Previous tensors refer to the adjacent pre-update node and are null initially.\par
\texttt{extract\_\allowbreak signals} receives state containing 'scalars' and 'tensors'. choose receives the same 'scalars' dictionary only. State resets per image; retain additional tensor history in state['tensors'] within the configured byte budget. Signal computation and history storage count toward runtime and memory costs.\par
Edit only the two function bodies using the exposed interface. Imports, extra helpers, module globals, model calls, file/network access, and sample/prompt/seed lookup are outside this interface. Model weights, cache payload and boundary, Prefix KV, scheduler, and evaluation settings remain framework-owned. Reference trajectories, future nodes, and quality scores are not runtime policy inputs.\par
\end{qwenprompt}

\begin{qwenprompt}{4. Analyze, diagnose, and propose}
Connect observed behavior to a testable mechanism hypothesis. Inspect regions with high NEW or REUSE frequency, including alternating patterns, and compare behavior across samples. Use counterexamples to revise assumptions.\par
You may change signal formulas, thresholds, stage-dependent conditions, and state usage. Build on any completed strategy or design a new rule, naming a completed strategy as its comparison parent. For each proposal, briefly state the change, supporting evidence, and hypothesis being tested.\par
Use diagnostics when existing results leave a specific question unresolved. For example, does a small average change hide large changes at a few positions, or could a new signal distinguish different refresh conditions? Choose existing trajectory inspection or a custom tensor probe, then use the result to guide the proposals.\par
Diagnostic options:\par
\begin{itemize}
\setlength{\itemsep}{2pt}\setlength{\parskip}{0pt}\setlength{\parsep}{0pt}
\item trajectory: read selected recorded nodes without model calls.
\item probe: run a custom \texttt{probe.py} implementing \texttt{extract\_\allowbreak signals}(tensors, state) with independent state and scalar outputs.
\end{itemize}
A probe replays the fixed development set with unchanged batch composition, but collects diagnostics only at selected samples and nodes. The framework checks images byte-for-byte and actions against the selected strategy's recorded run. Probe costs are tracked separately from formal evaluations. Large tensors are saved only when explicitly requested through \texttt{capture\_\allowbreak tensors}.\par
\end{qwenprompt}

\begin{qwenprompt}{5. Handoff, evaluation, and final selection}
At each handoff, write exactly one of these files in the current workspace:\par
A. \texttt{submission.json} — submit the requested batch of strategies:\par
\begin{lstlisting}
{"strategies":[{"id":"r01_s01","parent":"initial","path":"strategies/r01_s01",
"change":"short concrete change","evidence":"strategy IDs or observations",
"hypothesis":"what this change tests"}]}
\end{lstlisting}
Each strategy directory contains only \texttt{signals.py} and \texttt{updater.py}. IDs must be unique across the experiment. Submit exactly \texttt{requested\_\allowbreak new\_\allowbreak strategies} distinct packages.\par
B. \texttt{diagnostic\_\allowbreak request.json} — request a diagnostic before submitting:\par
\begin{lstlisting}
{"kind":"trajectory","strategy_id":"initial",
"sample_ids":["sample_id"],"steps":[3,4]}
\end{lstlisting}
For a custom probe, set kind="probe" and add "\texttt{probe\_\allowbreak path}":"\texttt{probe.py}". Optionally add "\texttt{capture\_\allowbreak tensors}":["latent"] to save those tensors at the selected nodes. Probe reruns consume the search-wide diagnostic budget (default: 9). After receiving results, continue the same round and submit strategies when ready.\par
The framework checks, freezes, generates, and evaluates submitted packages. You do not need to build your own benchmark to trial strategies before submission; the framework handles generation and evaluation after submission. Failed attempts consume submission slots. Each round starts with its configured batch and allows at most three additional submission batches for failed slots. After this limit, the framework advances using the successful archive; a round with no new successes retains the previous frontier. No separate report, research notebook, or self-reported check results are required.\par
Default schedule: 10 initial strategy slots in round 1, then 5 in each of rounds 2–9. Every strategy is evaluated on the same development samples, seeds, and configuration. Results are returned before the next round, using the same Agent session.\par
All results are retained regardless of whether loss improves. Every round continues to use the cumulative Pareto frontier and qualifying strategies outside it for feedback. Only after all 9 rounds (50 initial slots plus bounded replacements), use qualifying new strategies if any; otherwise use all completed new strategies. Using development means, select best prompt alignment (highest CLIPScore), best preference score (highest ImageReward), best reference fidelity (lowest LPIPS), lowest-NFE policy, and balanced policy (lowest existing loss). Select categories independently; ties use lower NFE, then lower generation time, then strategy ID. Categories may share a strategy. Test each unique strategy once on the independent test set; test scores never reselect representatives. Report zero qualifying strategies when using the fallback pool. The initial all-NEW control is excluded from final selection.\par
\end{qwenprompt}

\end{nolinenumbers}
\endgroup

%% file: prompts/wan21_search.tex
\begingroup
\begin{nolinenumbers}
\begin{qwenprompt}{1. Objective and scoring}
Design reusable whole-backbone residual-cache strategies for Wan2.1-T2V-1.3B. The current baseline development-mean quality scores are PSNR: 25.1022, SSIM: 0.8520, LPIPS: 0.0904, NFE: 44. Your goal is NFE approximately equal to or lower than this baseline, strictly higher development-mean PSNR and SSIM, and strictly lower development-mean LPIPS. Final qualification requires all three quality conditions and development-mean NFE \textless{}= 44. Use the framework's measured scores and gaps to guide revisions. Loss remains feedback and selects only the final balanced representative.\par
For each video:\par
\begin{lstlisting}
loss = sqrt(NFE) / (PSNR
              + 100*SSIM + 100 - 100*LPIPS)
\end{lstlisting}
Strategy loss is the mean of per-video losses over the fixed development set. There is no PSNR cap or loss normalization. Only the initial all-NEW control has an assigned loss of 1. JSON psnr=null means positive infinity, giving per-video formula loss=0. If the denominator is nonpositive, set that video's loss to \texttt{null}. Exclude the video from the mean loss and include it in all other metric averages.\par
Higher PSNR (pixel fidelity) and SSIM (structural fidelity) are better. Lower LPIPS (perceptual distance), NFE (full backbone calls), generation time, and loss are better. PSNR/SSIM/LPIPS compare with fixed matching all-NEW reference videos. Metrics are computed on paired frames, then averaged per video.\par
Generation time is measured separately; it is not a term in the loss formula.\par
\end{qwenprompt}

\begin{qwenprompt}{2. Information available}
Read \texttt{round\_\allowbreak input.json} in the current workspace.\par
The first round provides the initial all-NEW strategy and its measured results. Subsequent rounds provide every strategy on the current Pareto frontier, including its ID, complete code, mean loss, three mean quality scores, mean NFE, and mean generation time. Every qualifying new strategy outside the frontier is also supplied under \texttt{qualified\_\allowbreak outside\_\allowbreak pareto}. These two lists form the default union without repeating strategy code or scores.\par
The Pareto frontier contains strategies that no other evaluated strategy dominates: dominance requires being no worse on all three quality metrics, NFE, and generation time, and strictly better on at least one. This preserves multiple useful starting points rather than only the lowest-loss strategy. Both qualifying and nonqualifying frontier strategies are supplied with quality status and distances to the three quality boundaries and the NFE boundary.\par
Each request also provides the current round, requested number of new strategies, remaining budget, and new feedback. Feedback includes execution/submission errors, newly completed diagnostic results, and early-screening outcomes when applicable.\par
Available on demand at the supplied paths:\par
\begin{itemize}
\setlength{\itemsep}{2pt}\setlength{\parskip}{0pt}\setlength{\parsep}{0pt}
\item Historical strategy code, submission descriptions, and cumulative scores.
\item Per-video quality scores, NFE, time, and loss.
\item Per-node observations, added signals, actions, conditions, and operands.
\end{itemize}
\texttt{round\_\allowbreak input.json} lists direct per-strategy and per-sample paths under \texttt{on\_\allowbreak demand.strategy\_\allowbreak materials}. Read \texttt{trajectory\_\allowbreak and\_\allowbreak observations} directly; each JSONL line contains the shared observation and decision plus both branch executions. \texttt{history\_\allowbreak strategies} contains full code and mean scores for completed strategies outside the default pool, using the same entry format as pareto. \texttt{new\_\allowbreak feedback} carries execution/submission errors and diagnostic answers. Successful strategies are reviewed through their measured scores and material paths.\par
Read-only project code is available for inspecting the sampling and cache implementation.\par
\end{qwenprompt}

\begin{qwenprompt}{3. Mechanism and editable interface}
NEW evaluates the backbone and caches:\par
\begin{lstlisting}
residual = output_feature - input_feature
\end{lstlisting}
REUSE adds the cached residual to the current input feature and executes the output head. Decisions occur before the current full backbone prediction.\par
Each sampling step has conditional and unconditional branches. They use different text conditioning but the same input latent and the same feature after patch embedding. Signal extraction and choose run once per sampling step. Their single decision applies to both branches. NEW runs both full backbone predictions and updates their separate residual caches (2 NFE); REUSE uses both cached residuals (0 NFE). CFG combines the two predictions, then the scheduler updates the latent once.\par
Each strategy contains two editable function bodies:\par
\begin{itemize}
\setlength{\itemsep}{2pt}\setlength{\parskip}{0pt}\setlength{\parsep}{0pt}
\item \texttt{signals.py}: \texttt{extract\_\allowbreak signals}(tensors, state) Returns a dictionary of finite Python scalars, booleans, or null.
\item \texttt{updater.py}: choose(observation, signals, state) Returns \texttt{SkipAction(False)} for NEW or \texttt{SkipAction(True)} for REUSE.
\end{itemize}
The first request's interface object defines the nine base observations, their formulas, tensor positions, and supported operations. Use the base observations, derive new signals from exposed tensors, or combine both.\par
Tensor inputs are latent, feature, \texttt{previous\_\allowbreak latent}, and \texttt{previous\_\allowbreak feature}. They are isolated per-video copies. Previous tensors refer to the adjacent pre-update sampling node and are null initially.\par
\texttt{extract\_\allowbreak signals} receives state containing 'scalars' and 'tensors'. choose receives its 'scalars' dictionary only. State resets per video; retain additional tensor history in state['tensors'] within the configured per-video byte budget. Signal computation and history storage count toward runtime and memory costs.\par
Edit only the two function bodies using the exposed interface. Imports, extra helpers, module globals, model calls, file/network access, and sample/prompt/seed lookup are outside this interface. Model weights, cache payload and boundary, CFG, scheduler, and evaluation settings remain framework-owned. Reference trajectories, future nodes, and quality scores are not runtime policy inputs.\par
\end{qwenprompt}

\begin{qwenprompt}{4. Analyze, diagnose, and propose}
Connect observed behavior to a testable mechanism hypothesis. Inspect regions with high NEW or REUSE frequency, including alternating patterns, and compare behavior across samples. Use counterexamples to revise assumptions.\par
You may change signal formulas, thresholds, stage-dependent conditions, and state usage. Build on any completed strategy or design a new rule, naming a completed strategy as its comparison parent. For each proposal, briefly state the change, supporting evidence, and hypothesis being tested.\par
Use diagnostics when existing results leave a specific question unresolved. For example, does a small average change hide large changes at a few positions, or could a new signal distinguish different refresh conditions? Choose existing trajectory inspection or a custom tensor probe, then use the result to guide the proposals.\par
Diagnostic options:\par
\begin{itemize}
\setlength{\itemsep}{2pt}\setlength{\parskip}{0pt}\setlength{\parsep}{0pt}
\item trajectory: read selected recorded nodes without model calls.
\item probe: run a custom \texttt{probe.py} implementing \texttt{extract\_\allowbreak signals}(tensors, state) with separate diagnostic state per video and scalar outputs.
\end{itemize}
A probe replays only the requested samples with batch size 1 and collects diagnostics at the selected nodes. Available GPUs share these samples. The framework checks videos byte-for-byte and actions against the selected strategy's recorded run. Probe costs are tracked separately from formal evaluations. Large tensors are saved only when explicitly requested through \texttt{capture\_\allowbreak tensors}.\par
\end{qwenprompt}

\begin{qwenprompt}{5. Handoff, evaluation, and final selection}
At each handoff, write exactly one of these files in the current workspace:\par
A. \texttt{submission.json} — submit the requested batch of strategies:\par
\begin{lstlisting}
{"strategies":[{"id":"r01_s01","parent":"initial","path":"strategies/r01_s01",
"change":"short concrete change","evidence":"strategy IDs or observations",
"hypothesis":"what this change tests"}]}
\end{lstlisting}
Each strategy directory contains only \texttt{signals.py} and \texttt{updater.py}. IDs must be unique across the experiment. Submit exactly \texttt{requested\_\allowbreak new\_\allowbreak strategies} distinct packages.\par
B. \texttt{diagnostic\_\allowbreak request.json} — request a diagnostic before submitting:\par
\begin{lstlisting}
{"kind":"trajectory","strategy_id":"initial",
"sample_ids":["sample_id"],"steps":[3,4]}
\end{lstlisting}
For a custom probe, set kind="probe" and add "\texttt{probe\_\allowbreak path}":"\texttt{probe.py}". Optionally add "\texttt{capture\_\allowbreak tensors}":["latent"] to save those tensors at the selected nodes. Probe reruns consume the search-wide diagnostic budget (default: 9). After receiving results, continue the same round and submit strategies when ready.\par
The framework checks, freezes, generates, and evaluates submitted packages. You do not need to build your own benchmark to trial strategies before submission; the framework handles generation and evaluation after submission. Failed attempts consume submission slots. Each round starts with its configured batch and allows at most three additional submission batches for failed slots. After this limit, the framework advances using the successful archive; a round with no new successes retains the previous frontier. No separate report, research notebook, or self-reported check results are required.\par
Default schedule: 10 initial strategy slots in round 1, then 5 in each of rounds 2–9. Every strategy is evaluated on the same development samples, seeds, and configuration. Results are returned before the next round, using the same Agent session.\par
All results are retained regardless of whether loss improves. Every round continues to use the cumulative Pareto frontier and qualifying strategies outside it for feedback. Only after all 9 rounds (50 initial slots plus bounded replacements), the framework selects final representatives from all qualifying new strategies using development means: best reference fidelity (lowest LPIPS), fastest qualifying policy (lowest generation time), and balanced policy (lowest existing loss). Each category is selected independently; ties use lower NFE, then lower generation time, then strategy ID. Categories may select the same strategy. Unique strategies are evaluated once on the independent test set; test results never reselect representatives. If none qualify, select these same three categories from all completed new strategies and explicitly report that no strategy qualified. Retain the Pareto frontier, measured means, and quality gaps; qualification requirements and search budgets stay unchanged. The initial all-NEW control is excluded from final selection.\par
\end{qwenprompt}

\end{nolinenumbers}
\endgroup

%% file: appendix-policies.tex
\section{Discovered Frozen Policies}
\label{app:frozen-policies}

For each backbone, the listings below give the frozen \texttt{signals.py} and
\texttt{updater.py} used to obtain the AutoCache\textsubscript{Single} scores in
Tables~\ref{tab:quantitative-comparison} (image generation)
and~\ref{tab:quantitative-comparison-b} (video generation).
With \texttt{SkipAction}, \texttt{False} requests full computation and
\texttt{True} requests residual reuse.

\begingroup
\nolinenumbers
\definecolor{policycomment}{gray}{0.35}
\definecolor{policyrule}{gray}{0.75}
\lstdefinestyle{autocachepolicy}{
  language={},
  morekeywords={def,if,elif,else,for,in,return,is,not,and,or,True,False,None},
  morecomment=[l]{\#},
  morestring=[b]',
  morestring=[b]",
  basicstyle=\fontencoding{OT1}\fontfamily{pcr}\fontsize{8}{9}\selectfont,
  keywordstyle=\color{cvprblue},
  commentstyle=\color{policycomment},
  stringstyle=\color{black},
  numbers=left,
  numberstyle=\fontencoding{OT1}\fontfamily{pcr}\scriptsize\color{policycomment},
  numbersep=8pt,
  stepnumber=1,
  firstnumber=1,
  columns=fullflexible,
  keepspaces=true,
  showstringspaces=false,
  breaklines=true,
  breakatwhitespace=false,
  breakindent=1.5em,
  frame=t,
  rulecolor=\color{policyrule},
  framerule=0.4pt,
  framesep=3pt,
  xleftmargin=2em,
  xrightmargin=0.5em,
  aboveskip=5pt,
  belowskip=6pt,
  captionpos=t
}
\setcounter{lstlisting}{0}
\renewcommand{\thelstlisting}{S\arabic{lstlisting}}
\providecommand{\theHlstlisting}{}
\renewcommand{\theHlstlisting}{frozenpolicy.\arabic{lstlisting}}

\subsection{Qwen-Image-2.1}
\label{app:qwen-frozen-policy}

\begin{lstlisting}[style=autocachepolicy,
  caption={Qwen-Image-2.1: \texttt{signals.py}.},
  label={lst:qwen-signals}]
def extract_signals(tensors, state):
    if state['scalars'].get('branch_chosen', False):
        state['tensors'].clear()
        return {'direction_change': None}
    previous = tensors['previous_latent']
    if previous is None:
        return {'direction_change': None}
    delta = tensors['latent'].float() - previous.float()
    magnitude = max(float(delta.square().mean().sqrt().item()), 1e-8)
    old = state['tensors'].get('previous_delta')
    change = None
    if old is not None:
        old_magnitude = max(float(old.square().mean().sqrt().item()), 1e-8)
        change = float((delta / magnitude - old / old_magnitude).square().mean().sqrt().item())
    state['tensors']['previous_delta'] = delta.detach().clone()
    return {'direction_change': change}
\end{lstlisting}

\begin{lstlisting}[style=autocachepolicy,
  caption={Qwen-Image-2.1: \texttt{updater.py}.},
  label={lst:qwen-updater}]
def choose(observation, signals, state):
    node = state.get('node', 0)
    state['node'] = node + 1
    if not observation['has_reference'] or node < 6:
        return SkipAction(False)
    if not state.get('branch_chosen', False):
        direction = signals['direction_change']
        mode = 1
        change = observation['feature_rel_change']
        state['first_long_spacing'] = 5 if change is not None and change <= 0.027 else 6
        if direction is not None and direction <= 0.085:
            mode = 0
        elif direction is None or direction > 0.115 or change is None or change > 0.025:
            mode = 2
        state['mode'] = mode
        state['branch_chosen'] = True
    if state['mode'] == 2:
        if node < 9:
            return SkipAction(False)
        spacing = 8 if state.get('body_started', False) else state['first_long_spacing']
        tail = observation['sigma'] <= 0.16
        refresh = observation['consecutive_skips'] + 1 >= spacing
        if tail and not state.get('tail_refreshed', False):
            refresh = True
        if refresh:
            state['body_started'] = True
            if tail:
                state['tail_refreshed'] = True
        return SkipAction(not refresh)
    if state['mode'] == 0:
        if observation['sigma'] <= 0.16:
            refresh = not state.get('tail_refreshed', False)
            if refresh:
                state['tail_refreshed'] = True
            return SkipAction(not refresh)
        if state.get('cheap_body_calls', 0) >= 4:
            return SkipAction(True)
        spacing = state.get('spacing', 3)
        refresh = observation['consecutive_skips'] + 1 >= spacing
        if refresh:
            state['cheap_body_calls'] = state.get('cheap_body_calls', 0) + 1
            if spacing < 5:
                state['spacing'] = 5
            elif spacing < 6:
                state['spacing'] = 6
            else:
                state['spacing'] = 8
        return SkipAction(not refresh)
    if observation['sigma'] <= 0.20:
        refresh = observation['sigma'] <= 0.16 and not state.get('tail_refreshed', False)
        if refresh:
            state['tail_refreshed'] = True
        return SkipAction(not refresh)
    spacing = state.get('spacing', 3)
    refresh = observation['consecutive_skips'] + 1 >= spacing
    if refresh:
        state['spacing'] = min(spacing + 1, 6)
    return SkipAction(not refresh)
\end{lstlisting}

\subsection{FLUX3-Image-Klein-Base}
\label{app:flux-frozen-policy}

\begin{lstlisting}[style=autocachepolicy,
  caption={FLUX3-Image-Klein-Base: \texttt{signals.py}.},
  label={lst:flux-signals}]
def extract_signals(tensors, state):
    node = state['scalars'].get('node', 0)
    result = {'latent_cosine': None, 'latent_turn': None, 'feature_curvature_tail': None}
    if node != 13 and node != 14:
        return result
    history = state['tensors']
    for name in ['latent']:
        current = tensors[name]
        previous = tensors['previous_' + name]
        if previous is not None:
            if name == 'feature':
                current = current[:, ::4, ::4]
                previous = previous[:, ::4, ::4]
            delta = current.float() - previous.float()
            if node == 13:
                history[name + '_delta'] = delta.detach().clone()
            else:
                old_delta = history.get(name + '_delta')
                if old_delta is not None:
                    power = float(delta.square().mean().item())
                    old_power = float(old_delta.square().mean().item())
                    dot = float((delta * old_delta).mean().item())
                    if name == 'latent':
                        cosine = dot / max((power * old_power) ** 0.5, 1e-12)
                        result['latent_cosine'] = max(-1.0, min(1.0, cosine))
                        residual_power = max(0.0, power - dot * dot / max(old_power, 1e-12))
                        result['latent_turn'] = (residual_power / max(power, 1e-12)) ** 0.5
                    else:
                        projection = dot / max(old_power, 1e-12)
                        orthogonal = delta - old_delta * projection
                        local_curvature = orthogonal.square().mean(dim=-1).sqrt().flatten()
                        level = local_curvature.mean() * 0.0 + 0.9
                        local_tail = float(local_curvature.quantile(level).item())
                        result['feature_curvature_tail'] = local_tail / max(power ** 0.5, 1e-12)
    if node == 14:
        history.clear()
    return result
\end{lstlisting}

\noindent\begin{minipage}{\linewidth}
\begin{lstlisting}[style=autocachepolicy,
  caption={FLUX3-Image-Klein-Base: \texttt{updater.py}.},
  label={lst:flux-updater}]
def choose(observation, signals, state):
    k = state.get('node', 0)
    state['node'] = k + 1
    if k < 14:
        return SkipAction(False)
    if k == 14:
        cosine = signals.get('latent_cosine')
        extend = cosine is not None and cosine < 0.96
        if extend:
            state['schedule'] = (0, 1, 2, 3, 4, 5, 6, 7, 8, 9, 10, 11, 12, 13, 14, 15, 18, 21, 25, 29, 34, 39, 43, 47, 49)
        else:
            state['schedule'] = (0, 1, 2, 3, 4, 5, 6, 7, 8, 9, 10, 11, 12, 13, 15, 18, 21, 25, 29, 33, 37, 41, 44, 47, 49)
    fresh = not observation['has_reference'] or k in state['schedule']
    return SkipAction(not fresh)
\end{lstlisting}
\end{minipage}

\subsection{Wan2.1-T2V-1.3B}
\label{app:wan-frozen-policy}

\begin{lstlisting}[style=autocachepolicy,
  caption={Wan2.1-T2V-1.3B: \texttt{signals.py}.},
  label={lst:wan-signals}]
def extract_signals(tensors, state):
    return {}
\end{lstlisting}

\begin{lstlisting}[style=autocachepolicy,belowskip=0pt,
  caption={Wan2.1-T2V-1.3B: \texttt{updater.py}.},
  label={lst:wan-updater}]
def choose(observation, signals, state):
    step = state.get('step', 0)
    state['step'] = step + 1
    if step == 4:
        state['early_feature'] = observation['feature_rel_change']
    if step == 8:
        state['early_latent'] = observation['latent_rel_change']
    if step == 10:
        early = state.get('early_feature')
        latent = observation['latent_rel_change']
        feature = observation['feature_rel_change']
        mode = 0
        if early is not None and latent is not None and feature is not None and early > 0 and latent > 0:
            if early >= 0.00556:
                mode = -2 if feature < 1.02 * latent else -1
            elif feature >= 1.04 * latent:
                mode = 1
        state['mode'] = mode
    if step == 11 and state.get('mode', 0) == 0:
        early = state.get('early_latent')
        latent = observation['latent_rel_change']
        if early is not None and latent is not None and early > 0 and latent > 0:
            if latent >= 1.16 * early:
                state['mode'] = 3
            elif latent < 0.0058:
                state['mode'] = 2
    mode = state.get('mode', 0)
    warmup = 11 if mode == -2 or mode == 2 else 10 if mode == -1 else 13 if mode == 3 else 12
    period = 2 if step < 18 else 5 if step < 23 else 6 if step < 41 else 5
    if mode == -2:
        period = 2 if step < 16 else 5
    elif mode == 1 or mode == 2:
        period = 2 if step < 18 else 5
    elif mode == 3:
        period = 2 if step < 18 else 5 if step < 28 else 6
    refresh = (not observation['has_reference'] or step < warmup
               or step >= 48 or observation['consecutive_skips'] >= period - 1)
    return SkipAction(not refresh)
\end{lstlisting}

\endgroup